\pdfoutput=1
\documentclass[11pt]{article}
\usepackage[preprint]{acl}
\usepackage{times}
\usepackage{latexsym}
\usepackage[T1]{fontenc}
\usepackage[utf8]{inputenc}
\usepackage{microtype}
\usepackage{inconsolata}
\usepackage{graphicx}
\usepackage{amsmath,amssymb}
\usepackage{booktabs}
\usepackage{multirow}
\usepackage{makecell}
\usepackage{placeins}
\usepackage{adjustbox}
\usepackage{enumitem}
\usepackage{xcolor}
\usepackage{colortbl}
\definecolor{oursrow}{HTML}{E7EFFA}
\definecolor{grprow}{gray}{0.94}
\usepackage{CJKutf8}
\newenvironment{zh}{\begin{CJK}{UTF8}{gbsn}}{\end{CJK}}

\newcommand{\habsim}{\textup{\textsc{HabitusSim}}}
\newcommand{\DGP}{\textup{\textsc{DGP}}}
\newcommand{\GCE}{\textup{\textsc{GCE}}}
\newlength{\motivw}

\title{Flattened or Caricatured? Grounding LLM Social Simulators\\in Cross-Event Behavioral Habitus}
\author{
  \textbf{Zou Li\textsuperscript{1}},
  \textbf{Jinzhi Liao\textsuperscript{1}},
  \textbf{Hao Guo\textsuperscript{2}},
  \textbf{Chengye Wang\textsuperscript{3}},
  \textbf{Xiang Zhao\textsuperscript{1,}}\thanks{Corresponding author.} \\
  \normalsize \textsuperscript{1}National Key Laboratory of Big Data and Decision, National University of Defense Technology \\
  \normalsize \textsuperscript{2}Academy of Military Sciences \qquad
  \textsuperscript{3}Zhejiang University \\
  \small \texttt{\{lizou, liaojinzhi12, guo\_hao, xiangzhao\}@nudt.edu.cn} \quad \texttt{wangchengye@zju.edu.cn}
}

\begin{document}
\maketitle
\begin{abstract}
LLM social simulators are used to anticipate how an online crowd reacts to a rumour.
In real rumour events, the share of doubting comments can snowball from low to high, a rise often started by habitual skeptics (users who doubted in earlier events).
Compared with the same real users, LLMs given a profile flatten the doubt gap between habitual skeptics and others, while those reading past comments caricature it.
Simulated crowds doubt too early, damping the snowball or overshooting it once official posts enter the stream.
\habsim{} learns each user's habitus (a durable tendency to act) from past events, feeds it to an LLM agent as soft tokens and calibrates the agent to observed group doubt rates.
On held-out events it beats LLM-agent and frontier simulators on all seven crowd metrics (trajectory error 0.165 against 0.276) and puts the doubt in the right agents.
Replacing the 5\% most skeptical agents lowers crowd doubt, unlike a random 5\%, and at 10\% the untouched agents doubt 6.7\% less.

\end{abstract}

\section{Introduction}
\label{sec:intro}

\renewcommand{\textfraction}{0.05}\renewcommand{\topfraction}{0.9}
\begin{figure}[t]
\centering
\includegraphics[width=0.9\columnwidth]{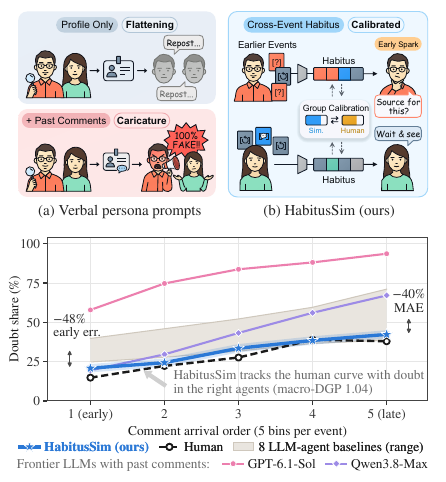}
\caption{Verbal personas flatten or caricature habitual skeptics and the simulated crowd doubts too early; \habsim{} learns a calibrated habitus from earlier events and follows the human doubt trajectory with the doubt in the right users.}
\label{fig:teaser}
\end{figure}

LLM-based social simulators fill a platform with agents that read, react and post \citep{park2022social,gao2023s3,yang2024oasis}, and are increasingly used to test how crowds respond to rumours \citep{mi2025mfllm,m2sim2026,posim2026}.
A misinformation researcher or platform preparing to debunk a rumour would ask who starts doubting, how fast doubt spreads and how the crowd receives an official statement.
Agents that do not vary like real people can produce a plausible crowd curve while assigning doubt to the wrong users.

In a rumour event on social media, \emph{doubt} is a comment that questions or counters the rumour.
In some events doubt \emph{snowballs}, with its share of comments rising from low early in the stream to high later on.
Following \citet{bourdieu1977outline}, we call a user's durable tendency to act across events their \emph{habitus}, inferred from their behaviour in other, earlier events.
\emph{Habitual skeptics}, users who doubted in earlier events, doubt more in new events and are over-represented in the \emph{spark}, the first doubting comments that start the rise (\S\ref{sec:motivation}).

Current simulators represent each user by a profile or by past posts as text, and audits of LLMs as human proxies rely on surveys or single responses \citep{wang2025flatten,cheng2023compost,stanceshift2026}.
None has been checked against the observed behaviour of the same users in a collective process.
Running this check, we find that frontier LLMs given a profile keep only part of the human gap in doubt rate between habitual skeptics and other users (\emph{flattening}), whereas given past comments as text they inflate it about threefold on average (\emph{caricature}; Figure~\ref{fig:teaser}a).
Words can tell a model that a user doubts, but not how often.
The simulated crowd also doubts too early (Figure~\ref{fig:teaser}, lower panel), and since both persona formats give almost the same crowd curve, the curve alone cannot show who carries the doubt.

\habsim{} learns each user's doubt frequency from behaviour (\S\ref{sec:method}).
A Habitus Encoder summarises a user's past actions as a mixture over practice styles shared by all users, and a Newcomer Prior predicts this mixture from the profile when a participant has no history.
The Habitus-Conditioned Agent, a fine-tuned LLM, reads the habitus as soft tokens alongside the visible posts, decides whether to doubt, comment or purely repost, and then writes.
Group Calibration ties the agent's decision probabilities, averaged over groups of users with similar pasts, to the rates observed in those groups.

On 77 held-out events, \habsim{} ranks first on all seven crowd metrics against LLM-agent simulators and frontier API agents, with a trajectory error of 0.165 against 0.276 for the best LLM-agent baseline (\S\ref{sec:exp}).
It keeps the human skeptic gap that trained models without a habitus lose, halves the group calibration error of a model trained to read past comments as text, and stays calibrated on newer events.
Replacing the 5\% most skeptical agents lowers crowd doubt while a random 5\% does not, and at twice that dose even the untouched agents end with 6.7\% less doubt.

Our contributions are:
\begin{enumerate}[nosep,leftmargin=*,label=(\arabic*)]
\item Weibo-Snowball and a behavioural fidelity audit against the same users, revealing flattening, caricature and premature crowd doubt (\S\ref{sec:motivation}).
\item \habsim{}, whose agents act on a habitus learned from cross-event behaviour and calibrated to observed group rates (\S\ref{sec:method}).
\item Experiments on crowd and individual fidelity and on newer events, and a counterfactual showing that a small skeptical minority drives the snowball (\S\ref{sec:exp}).
\end{enumerate}

\renewcommand{\textfraction}{0.2}\renewcommand{\topfraction}{0.7}%
\section{Related Work}
\label{sec:related}

\paragraph{LLM social simulators.}
LLM agents \citep{park2023generative} now simulate social-media platforms \citep{park2022social,gao2023s3,tornberg2023simulating}, million-agent societies \citep{yang2024oasis,piao2025agentsociety} and populations seeded from real users \citep{zhang2025socioverse}.
For misinformation, simulators replay real public-opinion events \citep{mou2024hisim,rumorsphere2025,posim2026}. On the Weibo corpus we use, MF-LLM \citep{mi2025mfllm} and M2Sim \citep{m2sim2026} give each agent a summary of the population state.
These systems represent users via profiles, recent peer actions or trait descriptions \citep{lagatta2026behavioral}. Evaluating them on population-level distributions leaves validation an open problem \citep{larooij2025review,anthis2025position}.
We instead learn each agent's disposition from past behaviour and test it on the same users, individually and in aggregate.

\paragraph{LLMs as human proxies.}
Conditioned LLMs reproduce subgroup response distributions \citep{argyle2023out} and classic experiments \citep{aher2023using}, but their synthetic samples vary too little \citep{bisbee2024synthetic,park2024diminished}.
Identity prompts flatten groups \citep{wang2025flatten} and persona prompts caricature them \citep{cheng2023compost}. Simulated surveys show both flaws \citep{cdp2026}, and networked agents converge on one accurate consensus \citep{chuang2024simulating}.
Proposed remedies add backstories \citep{moon2024anthology} or fine-tune models towards opinion distributions \citep{suh2025subpop}, as benchmarked by \citet{meister2025distributional}.
These studies score survey answers, single texts or synthetic agent networks. We track the same users across multi-turn collective interaction.

\paragraph{Continuous user representations.}
Personalised generation conditions an LLM on a user's history through retrieval \citep{salemi2024lamp}, per-user adapters \citep{tan2024oppu} or soft-prompt embeddings \citep{lester2021power,liu2025pplug}.
CURP \citep{wong2026curp} maps users to shared prototypes and soft tokens, and PHF \citep{wang2026phf} draws on Bourdieu's habitus to aggregate user history hierarchically.
Both predict one user's next text. We train for calibrated group rates.

\section{Motivating Study: Real and Simulated Doubt}
\label{sec:motivation}

\begin{figure*}[t]
\centering
\setlength{\motivw}{0.27\textwidth}%
\includegraphics[width=\motivw]{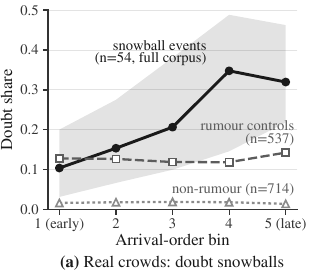}\hspace{0.18\motivw}%
\includegraphics[width=\motivw]{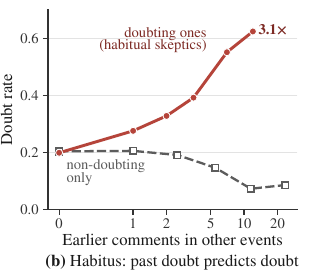}\hspace{0.18\motivw}%
\includegraphics[width=\motivw]{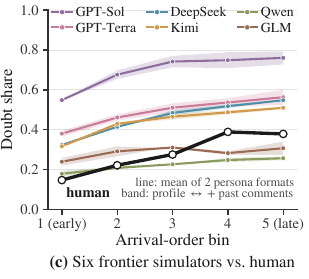}
\caption{Motivating study. (a) Doubt share climbs in snowball events and stays flat in control events (full corpus with local labels, 54 snowball events). (b) Doubt rate in a new event by the number of earlier doubting comments (red, habitual skeptics) or of earlier comments without doubt (grey). (c) In a closed comment stream, six frontier LLM simulators start with too much doubt and rise too little.}
\label{fig:motivation}
\end{figure*}

\subsection{Setting}
\label{sec:mot-setting}
The Weibo rumour corpus (rumdect; \citealp{ma2016detecting}) contains 4,664 events and 3.8M posts, whose user IDs link users across events.
Following MF-LLM, we distil an LLM labeller into a local classifier that marks whether each comment expresses doubt (Appendix~\ref{app:data}).
A user's history for an event comprises their posts in other events before its source post. A habitual skeptic has at least one doubting comment in this history.
Weibo-Snowball comprises 57 snowball events, selected from an API-labelled census of rumour events with at least 150 posts (Appendix~\ref{app:data}), plus rumour and non-rumour controls, all held out from training.

\subsection{Real crowds: habitual skeptics light the spark}
\label{sec:mot-real}
In the full corpus (local labels), snowballs occur in 4.9\% of rumour events (54) versus 0.34\% of non-rumour events and start with little doubt (Figure~\ref{fig:motivation}a).
Habitual skeptics doubt 9.5 percentage points more often than other users with a history, and the gap widens with the number of earlier doubts (Figure~\ref{fig:motivation}b).
They are over-represented among the first doubters in snowball events. Controlling for early doubt and event size, a ten-percentage-point increase in habitual skeptics among the first participants multiplies the odds of a snowball by 1.88.
In \S\ref{sec:rq-who} we intervene to test whether they act as a committed minority \citep{xie2011committed}.

\subsection{Simulated individuals: flattening and caricature}
\label{sec:mot-indiv}
Five frontier LLMs write, in its real context, the first comment of each of 1,000 participants in rumour events of the Weibo-Snowball census (half of them habitual skeptics\footnote{Here, users whose most recent earlier comment expressed doubt.}), from a profile alone or with three past comments, doubt statistics or trait words.
Let $P_{\text{sk}}$ and $P_{\text{oth}}$ be the observed doubt rates of habitual skeptics and other users, and $\hat P_{\text{sk}}$, $\hat P_{\text{oth}}$ the simulated rates for the same users in the same contexts. Disposition-gap preservation is the share of the human gap the simulator retains,
\begin{equation}
\DGP = \frac{\hat P_{\text{sk}} - \hat P_{\text{oth}}}{P_{\text{sk}} - P_{\text{oth}}},
\label{eq:dgp}
\end{equation}
where $\DGP=1$ is faithful, $\DGP<1$ is \emph{flattening} and $\DGP>1$ is \emph{caricature}.
We also report the group calibration error \GCE{}, the mean absolute error of the two groups' doubt rates.

Every model flattens the gap given only a profile (\DGP{} 0.02--0.83) and caricatures it when also given past comments (1.41--4.56).
Statistics and trait words push \DGP{} up to 9.64. The same ordering holds on 2025 crises after the models' training cut-off (Appendix~\ref{app:audit}).
A profile offers nothing to distinguish a habitual skeptic, and a phrase like ``often questions rumours'' specifies no frequency, leaving the model to rely on a stereotype.

\subsection{Simulated crowds: premature doubt and a damped snowball}
\label{sec:mot-crowd}
Six frontier LLMs replay each snowball event with 60 of its real participants in their observed order, from profiles with or without past comments.
Each agent reads the latest simulated posts and writes a comment or a pure repost (a share without text).
Most configurations exceed early human doubt by up to 3.4 times. All twelve damp the snowball, with a rise ratio (simulated over human increase in doubt share from the first to the last 40\% of comments) of 0.05--0.81 (Figure~\ref{fig:motivation}c).
Our experiments therefore also track who carries the doubt and add official posts (\S\ref{sec:setup}).
A faithful simulator must learn dispositions from behaviour, calibrate them to real group doubt rates and extend them to users without history.

\section{HabitusSim}
\label{sec:method}

\begin{figure*}[t]
\centering
\includegraphics[width=0.96\textwidth]{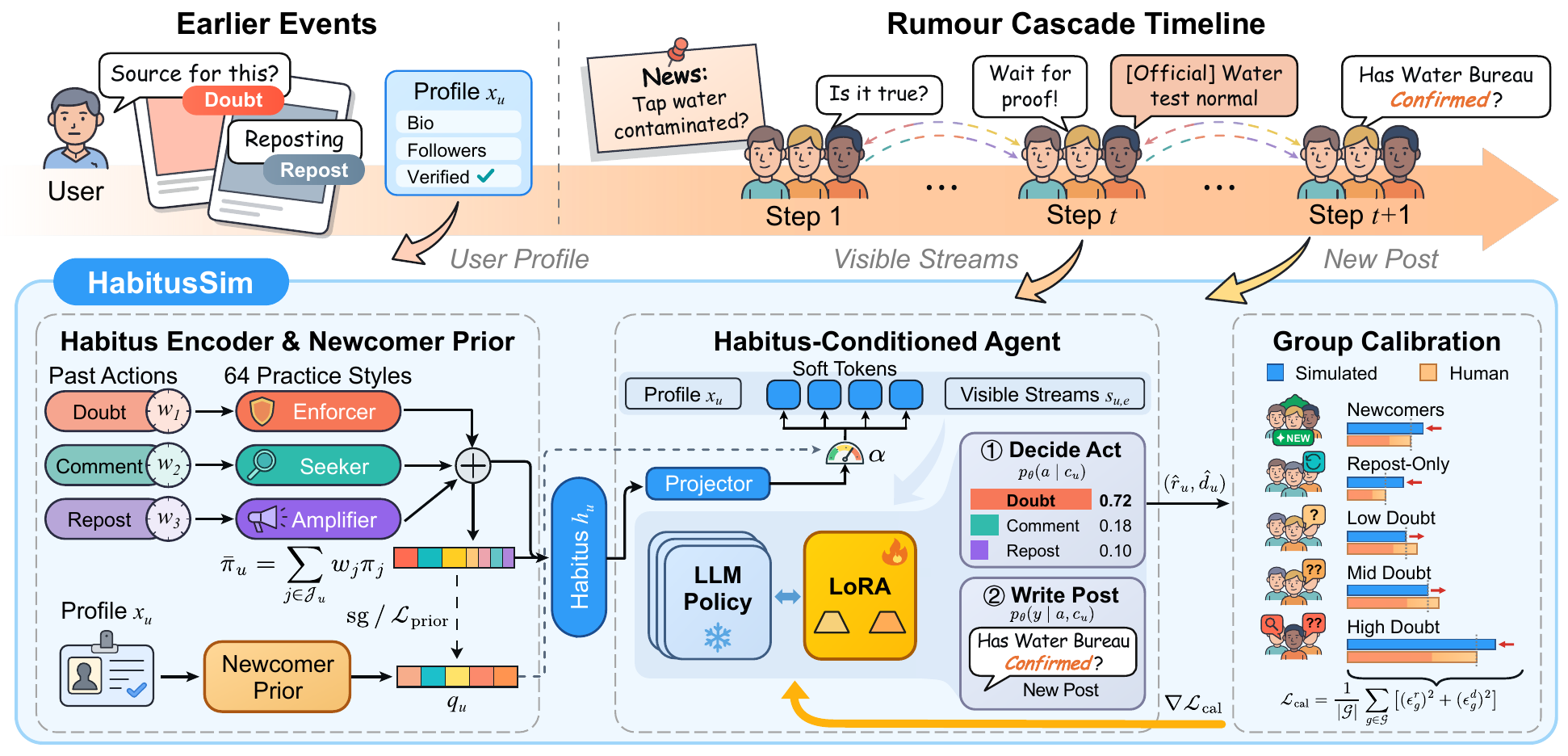}
\caption{Overview of \habsim{}. Past actions and the profile yield a habitus $h_u$ (left), the agent reads it as soft tokens beside the visible stream and decides before it writes (middle), and Group Calibration matches its group decision rates to human rates (right).}
\label{fig:method}
\end{figure*}

\paragraph{Task.}
\habsim{} (Figure~\ref{fig:method}) simulates each participant $u$ of a rumour event $e$ as an LLM agent that acts once, at the position where $u$ entered the real stream. The agent sees the user's profile $x_u$ (account statistics and self-description), a habitus $h_u$ computed from the user's behaviour in earlier events, and the visible stream $s_{u,e}$ of the source post and the latest posts before $u$ arrives. It outputs an act $a\in\mathcal{A}=\{\textsc{doubt},\textsc{comment},\textsc{repost}\}$ and text $y$, where \textsc{repost} denotes a pure repost with empty $y$. We model the agent as a policy $p_\theta$ that first chooses the act and then writes conditioned on it,
\begin{equation}
p_\theta(a,y\mid c_u)=p_\theta(a\mid c_u)\,p_\theta(y\mid a,c_u),
\label{eq:policy}
\end{equation}
with $c_u=(x_u,h_u,s_{u,e})$. Calibration targets the first factor, leaving text generation to the second. The habitus enters separately from the stream because in real crowds the \emph{climate}, the share of doubt among visible posts, and the habitus act additively on a user's doubt (Appendix~\ref{app:dynamics}).

\subsection{Habitus Encoder}
Since real doubt rates grow with the number of earlier doubting comments (\S\ref{sec:mot-real}), the encoder reads the history $\mathcal{J}_u$, up to 20 of the user's most recent actions in other events before the source post of $e$. A two-layer network $g$ encodes each past action $j$ as a practice vector $p_j=g(t_j,o_j,b_j,\rho_j,\delta_j)\in\mathbb{R}^d$ from the frozen text-encoder embedding $t_j$ of the action's text (or a learned vector for a pure repost), the source-post embedding $o_j$ of that event, a one-hot action type $b_j$, the labeller's doubt probability $\rho_j$ and the action's age $\delta_j$ in log days before $e$.

We express each practice as a mixture over $K{=}64$ shared practice styles $c_1,\dots,c_K\in\mathbb{R}^d$, stacked as the rows of $C\in\mathbb{R}^{K\times d}$. We pool these mixtures using age-decaying attention so that repeated and recent practice counts most:
\begin{equation}
\begin{aligned}
\pi_{jk}&=\operatorname*{softmax}_{k}\big(\cos(p_j,c_k)/\tau\big),\\
w_j&=\operatorname*{softmax}_{j\in\mathcal{J}_u}\big(v^{\top}p_j-\beta\,\delta_j\big),\\
\bar\pi_u&=\textstyle\sum_{j\in\mathcal{J}_u}w_j\,\pi_j .
\end{aligned}
\label{eq:habitus}
\end{equation}
Here $\pi_j=(\pi_{j1},\dots,\pi_{jK})$ is the mixture of action $j$, $\tau$ is a temperature, and the attention vector $v\in\mathbb{R}^d$ and decay rate $\beta\geq0$ are learned. Every user's mixture $\bar\pi_u$ lies on the same $K$-simplex, so the Newcomer Prior can predict it and we can inspect it (\S\ref{sec:rq-who}). A usage regulariser $\mathcal{L}_{\text{use}}$, defined as $\log K$ minus the entropy of the batch-mean mixture, keeps all styles active.

\subsection{Newcomer Prior}
Most participants have no earlier history, and a fixed default would give every newcomer the same habitus. The Newcomer Prior instead predicts a style mixture $q_u=\operatorname{softmax}(f(x_u))$ from the profile fields and the embedding of the self-description, where $f$ is a small network. The habitus combines the mixture with a vector $n_u$ of count statistics of the history (length, share of pure reposts, mean, last and maximum past doubt probability, and two history flags), all zero without history:
\begin{equation}
h_u=\big[\,C^{\top}\mu_u\,;\,n_u\big],\;\;
\mu_u=\begin{cases}\bar\pi_u, & \mathcal{J}_u\neq\emptyset\\ q_u, & \mathcal{J}_u=\emptyset\end{cases}
\label{eq:switch}
\end{equation}
On users with a history, we train the prior to match their mixture via $\mathcal{L}_{\text{prior}}=-\sum_k\operatorname{sg}(\bar\pi_{uk})\log q_{uk}$, where the stop-gradient $\operatorname{sg}$ shields the encoder.

\subsection{Habitus-Conditioned Agent}
The agent is Qwen3-8B \citep{yang2025qwen3} with LoRA adapters \citep{hu2022lora}. A two-layer projector maps $h_u$ to $m{=}4$ vectors $z_{u,1},\dots,z_{u,m}$ in the input embedding space, which become soft tokens \citep{lester2021power} after rescaling to the mean norm $\nu$ of the LLM's word embeddings. At inference a habitus strength $\alpha$ moves them away from the tokens $\sigma^{0}_{u,i}$ of the Newcomer Prior alone:
\begin{equation}
\begin{aligned}
\sigma_{u,i}&=\nu\,z_{u,i}/\lVert z_{u,i}\rVert,\\
\tilde\sigma_{u,i}&=\nu\,\frac{\sigma^{0}_{u,i}+\alpha\,(\sigma_{u,i}-\sigma^{0}_{u,i})}{\lVert \sigma^{0}_{u,i}+\alpha\,(\sigma_{u,i}-\sigma^{0}_{u,i})\rVert}.
\end{aligned}
\label{eq:soft}
\end{equation}
We use $\alpha{=}1$ during training (so $\tilde\sigma_{u,i}=\sigma_{u,i}$) and select $\alpha{=}1.5$ on validation events. As in classifier-free guidance \citep{ho2022classifier}, $\alpha{>}1$ steers away from the history-free tokens amplifying the individual signal that the long stream dilutes. The four soft tokens and their slot header occupy 12 prompt tokens in place of a text-history persona listing the user's past comments, while profile, source post and visible stream stay in plain text.

The agent implements Eq.~\eqref{eq:policy} by decoding. A response starts with the platform's pure-repost string or with an action tag, \texttt{[doubt]} or \texttt{[comment]}, followed by the text. The first-token probability $\hat r_u$ of the pure-repost string and the probability $\hat d_u$ of the doubt tag relative to the comment tag define the act distribution. We sample an act and, for a doubt or comment, generate the text and strip the tag.

\subsection{Group Calibration}
Teacher forcing scores each response individually without calibrating group-level doubt rates. We therefore group users by past behaviour into a set $\mathcal{G}$: no history, pure reposts only, and tertiles of past doubt rate among users who commented before. In a training batch, let $B_g$ be the users of group $g$ and $B^{\text{c}}_g\subseteq B_g$ those whose real response is a comment, with observed outcomes $r_u,d_u\in\{0,1\}$ for pure repost and doubt. With bars denoting means over the indicated users, Group Calibration penalises the group errors $\epsilon^{r}_g=\overline{\hat r}_{B_g}-\overline{r}_{B_g}$ and $\epsilon^{d}_g=\overline{\hat d}_{B^{\text{c}}_g}-\overline{d}_{B^{\text{c}}_g}$,
\begin{equation}
\mathcal{L}_{\text{cal}}=\tfrac{1}{|\mathcal{G}|}\textstyle\sum_{g\in\mathcal{G}}\big[(\epsilon^{r}_g)^2+(\epsilon^{d}_g)^2\big].
\label{eq:cal}
\end{equation}
The loss thus acts on the first factor of Eq.~\eqref{eq:policy}, from which the act is sampled.

We jointly train the encoder, prior, projector and LoRA weights by teacher forcing on each user's real first post in the training events, paired with the stream that user saw. Let $\mathcal{L}_{\text{NLL}}$ be the negative log-likelihood of the tagged real response. The objective adds $\mathcal{L}_{\text{cal}}$, $\mathcal{L}_{\text{prior}}$, $\mathcal{L}_{\text{use}}$ and the cross-entropy $\mathcal{L}_{\text{doubt}}$ of a linear doubt classifier on the last prompt state of comments, which keeps doubt readable in the agent's representation,
\begin{equation}
\mathcal{L}=\mathcal{L}_{\text{NLL}}+\textstyle\sum_{\ell}\lambda_{\ell}\mathcal{L}_{\ell},
\label{eq:obj}
\end{equation}
with weights $\lambda_{\ell}$ and details in Appendix~\ref{app:impl}.

\subsection{Simulation}
At test time the agents form a free-running crowd. Starting from the source post and the event's first real posts (\S\ref{sec:setup}), agents enter in their real arrival order in small steps, read the latest posts of the current stream as $s_{u,e}$ and append their outputs before the next step. Doubt can thus spread only through what agents write.

\section{Experiments}
\label{sec:exp}

We ask whether a learned habitus corrects both distortions of \S\ref{sec:motivation} and who drives the snowball:
\begin{itemize}[nosep,leftmargin=*]
\item \textbf{RQ1}: Does \habsim{} reproduce real doubt trajectories, with the doubt in the right agents?
\item \textbf{RQ2}: Do its agents keep the human skeptic gap at the right doubt rates?
\item \textbf{RQ3}: Which components drive this fidelity?
\item \textbf{RQ4}: Do the top skeptics drive the crowd?
\item \textbf{RQ5}: Does the habitus generalise to events newer than all training data?
\end{itemize}

\subsection{Setup}
\label{sec:setup}

\paragraph{Replay protocol.}
We replay the 77 held-out events of Weibo-Snowball, 57 snowball events and 20 control events (10 rumour events without a snowball, 10 non-rumour events). In each event, 60 real participants act in their real arrival order, the first 10 real posts seed the stream, and each agent sees the 10 most recent posts. 27\% of the agents have a history. Every system receives the same \emph{exogenous cues}, up to three real official or debunking posts at their real positions.

\paragraph{Metrics.}
Posts are labelled by the local and the API labeller (Appendices~\ref{app:data},~\ref{app:human}). Early and late error compare doubt share over the first and last 40\% of each stream, and control-event error the doubt level on the 20 control events. MAE and DTW compare five arrival-order bins, and KL the four label dimensions of \citet{mi2025mfllm}. \emph{Macro-\DGP{}} is the \DGP{} (Eq.~\eqref{eq:dgp}) between agents representing habitual skeptics and all other agents in the free-running crowd. Individuals are scored on the audit users of \S\ref{sec:motivation} with \DGP{}, \GCE{}, user-level calibration error (ECE) and act-type accuracy (formal definitions in Appendix~\ref{app:metrics}).

\paragraph{Baselines.}
All simulators share the events, stream, cues and metrics, and the eight LLM-agent simulators also share the Qwen3-8B backbone. MF-LLM \citep{mi2025mfllm} contributes Direct (State) agents acting on their profile and the visible posts, Social-Popular agents who also see posts by popular authors, and mean-field agents reading a population summary (mostly pure reposts, so no DTW). POSIM \citep{posim2026} simulates citizens as belief-desire-intention agents. Behavioral-Traits \citep{lagatta2026behavioral} conditions agents on behavioural trait descriptors, and RAG-history agents retrieve the user's own past comments \citep{salemi2024lamp,wang2026phf}. CURP \citep{wong2026curp} maps users to shared persona prototypes, and Anthology \citep{moon2024anthology} gives each agent a generated backstory. Frontier agents act on the profile and the latest past comments. A threshold model \citep{granovetter1978threshold} and a Hawkes process \citep{hawkes1971spectra} see the true cue labels and write no text. Profile-only SFT and Text-History SFT share our data and training, the latter reading past comments as text.

\subsection{Crowd-Level Fidelity (RQ1)}
\label{sec:rq-crowd}
\begin{table*}[t]
\centering
\small
\setlength{\tabcolsep}{9pt}
\setlength{\aboverulesep}{0pt}\setlength{\belowrulesep}{0pt}
\renewcommand{\arraystretch}{1.08}
\newcommand{\na}{\multicolumn{1}{c}{--}}
\newcommand{\grp}[1]{\rowcolor{grprow}\multicolumn{8}{l}{\textit{#1}} \\}
\begin{tabular}{lrrrrrrr}
\toprule
 & \multicolumn{4}{c}{Trajectory} & \multicolumn{1}{c}{Content} & \multicolumn{1}{c}{Controls} & \multicolumn{1}{c}{Gap} \\
\cmidrule(lr){2-5}\cmidrule(lr){6-6}\cmidrule(lr){7-7}\cmidrule(lr){8-8}
 & \makecell[rb]{Early\\err.$\downarrow$} & \makecell[rb]{Late\\err.$\downarrow$} & MAE$\downarrow$ & DTW$\downarrow$ & KL$\downarrow$ & \makecell[rb]{Ctrl.\\err.$\downarrow$} & \makecell[rb]{Macro-\\DGP$\to$1} \\
\midrule
\grp{Classical models}
Threshold (Granovetter) & 0.163 & 0.015 & 0.202 & 0.905 & \na & 0.192 & 0.05 \\
Hawkes (self-exciting) & 0.137 & \underline{0.014} & 0.192 & 0.847 & \na & 0.125 & $-$0.12 \\
\grp{Frontier API agents (profile + past comments)}
Qwen3.8-Max & 0.198 & 0.230 & 0.296 & 1.437 & 0.562 & 0.167 & \underline{1.14} \\
GPT-6.1-Sol & 0.493 & 0.520 & 0.538 & 2.623 & 1.615 & 0.347 & 0.64 \\
\grp{LLM-agent simulators (Qwen3-8B)}
Direct (State) & 0.266 & 0.087 & 0.321 & 1.610 & 1.386 & 0.156 & 0.23 \\
Social-Popular & 0.244 & 0.036 & 0.296 & 1.462 & 1.429 & 0.145 & $-$0.19 \\
MF-LLM & 0.331 & 0.076 & 0.387 & \na & 2.123 & 0.216 & $-$0.24 \\
POSIM (BDI) & 0.315 & 0.259 & 0.370 & 1.799 & 1.634 & 0.245 & 0.34 \\
Behavioral-Traits & 0.293 & 0.158 & 0.326 & 1.567 & 1.232 & 0.195 & 2.98 \\
RAG-history & 0.257 & 0.106 & 0.301 & 1.516 & 1.029 & 0.197 & 1.69 \\
CURP & 0.286 & 0.158 & 0.316 & 1.572 & 1.280 & 0.192 & 0.74 \\
Anthology backstory & 0.225 & 0.019 & 0.276 & 1.337 & 1.132 & 0.198 & 0.17 \\
\grp{Same data and training as ours (Qwen3-8B)}
Profile-only SFT & \underline{0.118} & 0.052 & \underline{0.177} & 0.786 & 0.099 & \underline{0.091} & 0.29 \\
Text-History SFT & 0.119 & 0.028 & \underline{0.177} & \underline{0.780} & \underline{0.098} & \textbf{0.083} & 0.51 \\
\midrule
\rowcolor{oursrow}\habsim{} (ours) & \textbf{0.116} & \textbf{0.013} & \textbf{0.165} & \textbf{0.727} & \textbf{0.088} & 0.092 & \textbf{1.04} \\
\bottomrule
\end{tabular}
\caption{Crowd-level fidelity on the 57 snowball events (Ctrl.\ err.: 20 control events), with identical exogenous cues. \textbf{Bold}: best; \underline{underlined}: second best. Ours and same-data rows: mean of 3 seeds. Full table: Table~\ref{tab:app-macro-full}.}
\label{tab:macro}
\end{table*}

\begin{figure}[t]
\centering
\includegraphics[width=\columnwidth]{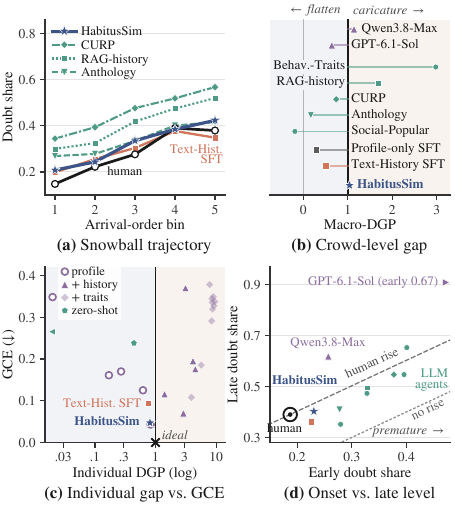}
\caption{Crowd and individual fidelity: (a) doubt trajectory in snowball events with real cues, (b) macro-\DGP{}, (c) individual \DGP{} (log scale, values below 0.02 at the left edge) against \GCE{} on the audit users, (d) early against late doubt share.}
\label{fig:crowd}
\end{figure}

\paragraph{\habsim{} tracks the human trajectory.}
In Table~\ref{tab:macro}, \habsim{} follows the human trajectory most closely, with an MAE of 0.165 against 0.276 for the best LLM-agent baseline and 0.296 for the best frontier agent. The baselines answer the first cues with widespread doubt, whereas \habsim{} starts low (early error 0.116, against 0.137 for the Hawkes process with true cue labels and at least 0.198 for LLM-agent and frontier simulators) and ends at the human level (late error 0.013; Figure~\ref{fig:crowd}a). Its posts also match the human label distribution (KL 0.088, LLM-agent and frontier simulators at least 0.56). The threshold and Hawkes models reach the human late level from the true cue labels (late error 0.015 and 0.014), but without individuals their crowds carry no skeptic gap (macro-\DGP{} 0.05 and $-$0.12).

\paragraph{Persona-driven crowds doubt prematurely.}
Every LLM-agent and frontier simulator starts above the human onset (Figure~\ref{fig:crowd}d). Both frontier agents overshoot the rise in doubt (rise ratio 1.79 for Qwen3.8-Max and 1.19 for GPT-6.1-Sol, whereas \habsim{} recovers 0.85 of it), though both damped it in the closed stream of \S\ref{sec:motivation} (Table~\ref{tab:app-noexo}). GPT-6.1-Sol doubts most prematurely, starting at 0.669 against a human 0.187 and ending at 0.909 against 0.390. A verbal persona cannot specify how strongly each user reacts to what they read, so the crowd follows the shared stream rather than the individual users behind it.

\paragraph{Only the habitus keeps the gap inside the crowd.}
The variants trained on our data also follow the human curve (MAE 0.177). On control events \habsim{} keeps a low error (0.092, Text-History SFT 0.083), so the habitus adds no spurious doubt without a snowball. Macro-\DGP{} separates them (Figure~\ref{fig:crowd}b), rising from 0.29 for the profile-only variant and 0.51 for Text-History SFT to 1.04 for \habsim{}, which keeps the human gap. The LLM-agent simulators split as in the audit, with popularity cues reversing the gap (Social-Popular) and trait descriptors tripling it (Behavioral-Traits). Training on behaviour removes the caricature seen in persona-driven crowds, yet without a habitus the gap stays flattened. The frontier Qwen3.8-Max comes closest to the human gap (1.14), but in a crowd that doubts too early (early error 0.198).

\subsection{Individual Fidelity (RQ2)}
\label{sec:rq-indiv}
\begin{table}[t]
\centering
\small
\setlength{\tabcolsep}{4pt}
\setlength{\aboverulesep}{0pt}\setlength{\belowrulesep}{0pt}
\renewcommand{\arraystretch}{1.08}
\newcommand{\na}{\multicolumn{1}{c}{--}}
\newcommand{\grp}[1]{\rowcolor{grprow}\multicolumn{5}{l}{\textit{#1}} \\}
\begin{tabular}{lrrrr}
\toprule
 & DGP$\to$1 & GCE$\downarrow$ & ECE$\downarrow$ & \makecell[rb]{Type\\acc.$\uparrow$} \\
\midrule
\grp{Frontier LLMs (mean of 5)}
profile & 0.38 & 0.169 & \na & \na \\
+ past comments & 3.22 & 0.185 & \na & \na \\
+ statistics & 7.71 & 0.282 & \na & \na \\
+ traits & 8.20 & 0.312 & \na & \na \\
\grp{Qwen3-8B}
zero-shot, profile & $-$0.05 & 0.265 & 0.270 & 0.459 \\
zero-shot, + comments & 0.44 & 0.238 & 0.256 & 0.462 \\
Text-History SFT & \underline{0.76} & \underline{0.094} & \underline{0.103} & \underline{0.605} \\
\midrule
\rowcolor{oursrow}\habsim{} (ours) & \textbf{0.81} & \textbf{0.047} & \textbf{0.090} & \textbf{0.609} \\
\bottomrule
\end{tabular}
\caption{Individual fidelity on 1,000 audit users (half habitual skeptics). DGP is relative to the human gap under API labels; GCE and ECE use local labels. \textbf{Bold}: best; \underline{underlined}: second best. Per-model rows: Tables~\ref{tab:app-audit},~\ref{tab:app-indiv-full}.}
\label{tab:indiv}
\end{table}

On the 1,000 audit users, \habsim{} has the lowest \GCE{} (0.047) and the \DGP{} closest to 1 at 0.81 among the systems of Table~\ref{tab:indiv} (0.68 with local labels; Figure~\ref{fig:crowd}c). Frontier agents flatten the gap given a profile (0.38) and caricature it more the more explicit the persona, from 3.22 with past comments to 8.20 with traits, while the zero-shot backbone flattens it. Text-History SFT, which reads past comments as text, reaches a similar gap (0.76) at the wrong group rates, where the Habitus Encoder halves its \GCE{} (0.047 against 0.094). The learned habitus preserves doubt frequencies that text histories lose.

\subsection{Component Analysis (RQ3)}
\label{sec:rq-ablation}
\begin{table}[t]
\centering
\small
\setlength{\tabcolsep}{3pt}
\setlength{\aboverulesep}{0pt}\setlength{\belowrulesep}{0pt}
\renewcommand{\arraystretch}{1.08}
\newcommand{\grp}[1]{\rowcolor{grprow}\multicolumn{6}{l}{\textit{#1}} \\}
\begin{adjustbox}{max width=\columnwidth}
\begin{tabular}{lrrrrr}
\toprule
 & \multicolumn{2}{c}{Individual} & \multicolumn{3}{c}{Crowd} \\
\cmidrule(lr){2-3}\cmidrule(lr){4-6}
 & GCE$\downarrow$ & \makecell[rb]{Type\\acc.$\uparrow$} & \makecell[rb]{Early\\err.$\downarrow$} & MAE$\downarrow$ & \makecell[rb]{Macro-\\DGP$\to$1} \\
\midrule
\rowcolor{oursrow}\habsim{} (full) & \underline{0.047} & \textbf{0.609} & \textbf{0.116} & \underline{0.165} & \textbf{1.04} \\
\grp{Ablations}
w/o habitus & 0.132 & 0.590 & \underline{0.118} & 0.177 & 0.29 \\
w/o Newcomer Prior & 0.050 & 0.597 & 0.125 & 0.172 & \underline{0.80} \\
w/o practice styles & 0.064 & \underline{0.605} & 0.131 & 0.173 & 0.77 \\
counts only & 0.065 & 0.602 & 0.120 & \textbf{0.163} & 0.34 \\
w/o Group Calibration & \textbf{0.042} & \textbf{0.609} & 0.135 & 0.177 & 0.56 \\
\grp{Same data, history as text}
Text-History SFT & 0.094 & \underline{0.605} & 0.119 & 0.177 & 0.51 \\
\bottomrule
\end{tabular}
\end{adjustbox}
\caption{Ablations. Individual: 1,000 audit users; crowd: 57 snowball events, mean of 3 seeds. \textbf{Bold}: best; \underline{underlined}: second best. Full table in Table~\ref{tab:app-ablation-full}.}
\label{tab:ablation}
\end{table}

\begin{figure}[t]
\centering
\includegraphics[width=\columnwidth]{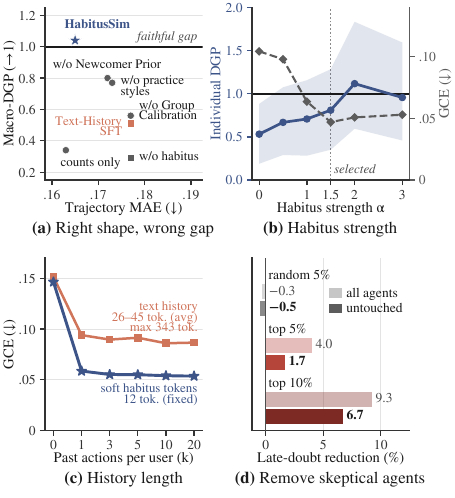}
\caption{Components and counterfactual: (a) trajectory MAE against macro-\DGP{} per ablation, (b) individual \DGP{} (bootstrap band) and \GCE{} against habitus strength $\alpha$, (c) \GCE{} against the number of past actions $k$. (d) Drop in late doubt when random or the most skeptical agents become Newcomer-Prior agents.}
\label{fig:components}
\end{figure}

\paragraph{The right shape is not the right mechanism.}
Ablations vary far more in macro-\DGP{} than in MAE (Table~\ref{tab:ablation}, Figure~\ref{fig:components}a). Without the habitus, the profile-only model still tracks much of the crowd curve (MAE 0.177), but macro-\DGP{} drops from 1.04 to 0.29. Keeping the count statistics $n_u$, which include past doubts, without practice styles gives a low MAE (0.163) but a macro-\DGP{} of only 0.34. Counts shift the act prior but miss which form of doubt fits a context (doubt AUC 0.57 against 0.78 for the full agent; Appendix~\ref{app:protos}). Counts give the rate without the kind of doubter, text gives the kind without the rate, and the habitus gives both.

\paragraph{Calibration, prior and styles.}
Removing Group Calibration (Eq.~\eqref{eq:cal}) leaves the audit scores intact (individual \DGP{} 1.01, \GCE{} 0.042) but gives the worst early error (0.135) and lowers macro-\DGP{} to 0.56. The loss anchors each group's per-step act rates, above all for the 73\% of agents without a history, who set the onset of doubt. A learned constant in place of the Newcomer Prior gives all history-less agents one disposition (macro-\DGP{} 0.80), and attention pooling in place of practice styles loses group calibration (\GCE{} 0.064). Every ablation flattens the crowd (macro-\DGP{} 0.29 to 0.80), so each component keeps skeptics distinct.

Raising habitus strength to $\alpha{=}3$ moves agents out of flattening without caricature (\DGP{} at most 1.12, Figure~\ref{fig:components}b). At any history length, four soft tokens (12 prompt tokens) calibrate better than text histories of 26 to 45 tokens on average, up to 343 for the most active users (Figure~\ref{fig:components}c, Table~\ref{tab:app-history}).

\subsection{Who Drives the Snowball (RQ4)}
\label{sec:rq-who}

Beyond the observational link of \S\ref{sec:mot-real}, habitual-skeptic agents in our crowds doubt more with an odds ratio of 1.77 (human 1.54), whereas baselines flatten this effect (Direct 1.03) or caricature it (Behavioral-Traits 40.9). We then give the agents with the most skeptical habitus a Newcomer-Prior habitus, keeping their profile (Figure~\ref{fig:components}d). Replacing the top 5\% (three agents per event) lowers late doubt by 4.0\% and doubting posts by 6.1\%, while a random 5\% leaves late doubt unchanged ($+$0.3\%; Appendix~\ref{app:tables}). Replacing the top 10\% lowers late doubt by 9.3\% and the early-to-late rise by 17.4\%. Even untouched agents then doubt 6.7\% less late. The top 5\% are mostly habitual skeptics (60\%, against 9\% of all agents).

This matches committed-minority dynamics, where a small group sways the majority by changing what it sees \citep{xie2011committed,centola2018tipping}. The top fifth of users by earlier doubt put 20.8\% of their habitus mass on doubting styles such as an anti-rumour enforcer, a bait-calling cynic and an information seeker, against 5.8\% for others (Appendix~\ref{app:protos}). Users whose early presence predicted take-off thus set the crowd's climate.

\vspace{-2pt}
\subsection{Generalisation to Newer Events (RQ5)}
\label{sec:rq-transfer}

Simulators matter most for events that have not happened yet, whose real reaction appears in no training data. We take three 2025 crises from POSIM-2025 \citep{posim2026}, after the 2011--2015 training events of \habsim{} and the training cut-off of its Qwen3-8B backbone. On 600 users, \habsim{} without retraining reaches a \GCE{} of 0.088, below all twelve configurations of three frontier agents in four persona formats (0.109 to 0.233) and the zero-shot backbone (0.307 to 0.368; Table~\ref{tab:app-d3-within}). Re-anchoring only the practice styles on unlabelled 2025 posts lowers it to 0.084.

On these unseen events the frontier agents again flatten the cross-crisis critical habitus given a profile and caricature it given past comments, statistics or traits, in all nine configurations (Table~\ref{tab:app-d3}). Where humans carry no doubt across crises (gap $-$0.067), statistics invent a gap of $+$0.11 to $+$0.36. \habsim{} never caricatures ($+$0.024).

\vspace{-2pt}
\section{Conclusion}
\label{sec:conclusion}

Against the real users they model, LLM simulators flatten habitual skeptics when given a profile, caricature them when given past comments, and form crowds that doubt too early.
A crowd curve can have the right shape even when doubt comes from the wrong agents, so simulator evaluations should report both the curve and who drives the collective dynamics.
\habsim{} learns dispositions from behaviour, calibrates individuals to group doubt rates, places crowd doubt in the right people and supports counterfactuals on who drives a snowball.

\section*{Limitations}

All doubt labels for real and simulated posts come from an LLM labeller and the local classifier distilled from it ($\kappa{=}0.80$ on held-out comments); in a blinded check, the labeller agrees with three annotators as well as they agree with each other, on human and simulated comments (Appendix~\ref{app:human}). Our main data come from a single platform and language (Chinese Weibo), with transfer tested on three 2025 crises. The replay protocol fixes who participates and in what order, so we model what participants do rather than whether they take part; of the simulated agents, 27\% have an earlier history, and the rest use the Newcomer Prior. \habsim{} relies more on cross-event habitus than on immediate peer conformity, and the LLM-agent simulators and frontier agents run with one seed.

\section*{Ethics Statement}

We use public research corpora (the Weibo rumour corpus, POSIM-2025 and RumourEval-2019) under their licences. We pseudonymise user identifiers and release labels and user-level features only in that form. We paraphrase examples in the main text and quote short public comments in the appendix without user identifiers. Simulated doubt comes from the model and must not be attributed to real individuals. A calibrated rumour simulator could be misused to design more effective rumour campaigns or to target habitual skeptics. We do not release components optimised for persuasion, and counterfactual removal of habitual skeptics is an analysis of the simulator rather than a recommendation for intervention.

\bibliography{refs}

\appendix
\raggedbottom
\renewcommand{\topfraction}{0.9}\renewcommand{\dbltopfraction}{0.9}
\renewcommand{\bottomfraction}{0.6}\renewcommand{\textfraction}{0.07}
\renewcommand{\floatpagefraction}{0.85}\renewcommand{\dblfloatpagefraction}{0.85}
\setcounter{topnumber}{3}\setcounter{dbltopnumber}{3}\setcounter{totalnumber}{4}
\FloatBarrier
\section{Data and Labels}
\label{app:data}

\begin{table*}[tp]
\centering
\small
\setlength{\tabcolsep}{6pt}
\setlength{\aboverulesep}{0pt}\setlength{\belowrulesep}{0pt}
\renewcommand{\arraystretch}{1.15}
\begin{tabular}{@{}llll@{}}
\toprule
Dataset & Source & Size & Role \\
\midrule
Weibo rumour corpus (rumdect) & \citet{ma2016detecting} & 4,664 events / 3.80M posts & real dynamics, training \\
\rowcolor{oursrow}Weibo-Snowball (ours) & census subset of rumdect & 57 + 29 + 28 events & audit and replay benchmark \\
POSIM-2025 & \citet{posim2026} & 3 crises / 190k posts & newer crises (transfer) \\
RumourEval 2019 & \citet{gorrell2019semeval} & 267 threads & cross-platform echo \\
\bottomrule
\end{tabular}
\caption{Datasets. Weibo-Snowball (snowball events, rumour controls, non-rumour controls) is held out from all training. The POSIM-2025 crises post-date our training events and Qwen3-8B backbone.}
\label{tab:app-data}
\end{table*}

\paragraph{Corpora.}
Table~\ref{tab:app-data} lists the four datasets. The Weibo rumour corpus (rumdect; \citealp{ma2016detecting}) is the corpus of MF-LLM and M2Sim \citep{mi2025mfllm,m2sim2026}, taken from the MF-LLM repository.\footnote{\url{https://github.com/Miracle1207/Mean-Field-LLM}} Its 3,800,992 posts carry user ids, timestamps and repost chains, so a user's behaviour can be followed across events: 1.57M users and 333,967 user--event pairs with earlier history.
POSIM-2025 \citep{posim2026} covers three Weibo crises of 2025 (189,946 posts) whose pseudonymised accounts link across crises.\footnote{\url{https://github.com/DeepCogLab/posim}}
RumourEval 2019 \citep{gorrell2019semeval} contains English Twitter and Reddit threads with stance labels and checks the real dynamics on other platforms.\footnote{\url{https://doi.org/10.6084/m9.figshare.8845580}}

\paragraph{Weibo-Snowball.}
Event-level doubt from keyword proxies correlates only 0.39--0.52 with LLM labels, so events cannot be screened by keywords. We instead label a census: all 1,195 rumour events with at least 150 posts and 150 random non-rumour events, with up to 50 early and 100 late comments per event and a tripled budget for events that reach $z{>}1.5$. An event \emph{snowballs} if its early-to-late doubt share rises with a two-proportion $z{>}3$; 300 within-event label shuffles per event give the false-positive rate. In the uniformly random wave 8.0\% of rumour events snowball against 0.7\% of non-rumour events, and in total 57 events snowball where shuffling expects fewer than one. These 57 events, 29 rumour controls ($|z|{<}1$) and 28 non-rumour controls form the benchmark. The crowd replays use the 57 snowball events and 10 controls of each kind, 77 events in total.

\paragraph{Labels.}
Following MF-LLM, every comment is labelled on rumour intention, belief, stance and sentiment by DeepSeek-V4-Flash. A comment expresses \emph{doubt} if its belief is ``doubt'' or its rumour intention is ``counter''. Text-free reposts are \emph{pure reposts} and receive no label.
To label the full corpus (1.98M comments) and every simulation run, we distil the API labeller into a local classifier.
\begin{zh}
Qwen3-8B with LoRA ($r{=}16$, all projections) reads \texttt{话题：\{topic\}\textbackslash n评论：\{text\}\textbackslash n判断：}, and its last-token hidden state feeds one classification head per label dimension plus a direct doubt head that gives $p_\text{doubt}$.
\end{zh}
It is trained for one epoch on 198k API-labelled comments, split by event so that no comment of a validation or test event, nor the earlier history of its users, enters training.
On 19,728 test comments from 131 events the local labeller agrees with the API labeller at doubt $\kappa{=}0.80$, above the agreement between two API models (0.78). It reproduces the event-level early-to-late doubt change at Pearson $r{=}0.80$ with an error (MAE 0.046) below the events' own sampling error (median s.e.\ 0.062), and agrees with the API labeller on simulator-generated text at $\kappa{=}0.92$. Table~\ref{tab:app-labeller-local} compares it with a linear probe trained on frozen bge-m3 embeddings.

\begin{table}[tp]
\centering\small
\setlength{\tabcolsep}{6pt}
\setlength{\aboverulesep}{0pt}\setlength{\belowrulesep}{0pt}
\renewcommand{\arraystretch}{1.12}
\newcommand{\grp}[1]{\rowcolor{grprow}\multicolumn{3}{l}{\textit{#1}} \\}
\begin{tabular}{lr>{\columncolor{oursrow}}r}
\toprule
Test set (131 events) & bge-m3 probe & LoRA (ours) \\
\midrule
\grp{Comment level}
doubt $\kappa$ & 0.58 & \textbf{0.80} \\
rumour intention acc. & 0.90 & \textbf{0.95} \\
belief acc. & 0.87 & \textbf{0.94} \\
stance acc. & 0.64 & \textbf{0.79} \\
sentiment acc. & 0.79 & \textbf{0.88} \\
\grp{Event level (early-to-late doubt change)}
Pearson $r$ & 0.59 & \textbf{0.80} \\
MAE & 0.068 & \textbf{0.046} \\
\bottomrule
\end{tabular}
\caption{Local labeller against the API labeller on held-out events, with a linear probe on frozen bge-m3 embeddings as reference.}
\label{tab:app-labeller-local}
\end{table}

\paragraph{Cross-event history and phases.}
A user's history for event $e$ contains only posts in \emph{other} events made strictly before $e$'s source post. A \emph{habitual skeptic} has at least one doubting comment in this history, \emph{other users} have history but no doubting comment, and users without history are newcomers. Phases follow arrival order, since time-uniform windows would put about 95\% of posts in the first window. For the snowball test and the real-dynamics analyses, early is the first 20\% of an event's posts and late the last 40\%. The crowd metrics of \S\ref{sec:exp} compare the first and the last 40\% of the simulated stream, and trajectories use five arrival-order bins.

\FloatBarrier
\section{Evaluation Metrics}
\label{app:metrics}

All metrics compare simulated posts with the real posts of the same event, with doubt and pure reposts as defined in Appendix~\ref{app:data}. Each post has a relative arrival position $f=i/n_e$, with $i=0,\ldots,n_e-1$ its index among the $n_e$ real posts of event $e$, and each agent takes the position of the user it replays. For a window $W\subseteq[0,1)$, $D_e(W)$ and $\hat D_e(W)$ are the shares of doubting comments among the real and the simulated comments of $e$ in $W$, with pure reposts left out. The early window is $[0,0.4)$, the late window $[0.6,1)$, and the five arrival-order bins are $b_k=[\frac{k-1}{5},\frac{k}{5})$.

\paragraph{Crowd trajectory.}
These metrics use the snowball events. An event is valid (\emph{Valid ev.}) when its simulated stream has comments in both the early and the late window. Over the set $\mathcal{E}$ of valid events,
\begin{equation}
\begin{aligned}
\text{Early err.}&=\tfrac{1}{|\mathcal{E}|}\textstyle\sum_{e}\big|\hat D_e(\text{early})-D_e(\text{early})\big|,\\
\text{Late err.}&=\big|\tfrac{1}{|\mathcal{E}|}\textstyle\sum_{e}\big(\hat D_e(\text{late})-D_e(\text{late})\big)\big|,\\
\text{Rise ratio}&=\frac{\sum_{e}\big(\hat D_e(\text{late})-\hat D_e(\text{early})\big)}{\sum_{e}\big(D_e(\text{late})-D_e(\text{early})\big)}.
\end{aligned}
\label{eq:app-traj}
\end{equation}
A rise ratio of 1 reproduces the human rise, lower values damp it and higher values overshoot it. MAE averages $|\hat D_e(b_k)-D_e(b_k)|$ over all event--bin cells where both shares exist. DTW drops empty bins, aligns the simulated and human curves of each event by dynamic time warping with cost $|\hat D_e(b_i)-D_e(b_j)|$ and averages the unnormalised path cost over events, so a rise that comes one bin early or late is not penalised as a miss. Repost error is the same cell-wise gap for the share of pure reposts among all posts, averaged over snowball, rumour-control and non-rumour-control events. Control-event error is $|\hat D_e-D_e|$ for the doubt share of the whole stream, averaged within the 10 rumour and the 10 non-rumour controls and then across both.

\paragraph{Content.}
For each of the four label dimensions of MF-LLM \citep{mi2025mfllm} (rumour intention, belief, stance, sentiment), let $p_{e,m}$ and $q_{e,m}$ be the human and simulated label distributions of event $e$ on dimension $m$, each count smoothed by $10^{-3}$. With $\mathcal{E}_m$ the events with at least five comments on each side,
\begin{equation}
\text{KL}=\tfrac{1}{4}\textstyle\sum_{m}\tfrac{1}{|\mathcal{E}_m|}\sum_{e\in\mathcal{E}_m}\mathrm{KL}\big(p_{e,m}\,\Vert\,q_{e,m}\big).
\label{eq:app-kl}
\end{equation}

\paragraph{Gap and calibration.}
Macro-\DGP{} applies Eq.~\eqref{eq:dgp} inside the free-running crowds of all 77 events. Agents whose user commented in earlier events are split into habitual skeptics (at least one earlier doubting comment) and other users. The simulated rates come from the agents' outputs, the human rates from the same users' real first posts, and a pure repost counts as no doubt. Individual scores use the 1,000 audit users of \S\ref{sec:mot-indiv}, grouped by their most recent earlier comment (Appendix~\ref{app:audit}). A user's simulated doubt probability $\hat p_u$ is the share of doubting outputs over the samples drawn for $u$ (five at temperature 1 on Qwen3-8B, one for frontier agents), where a pure repost counts as no doubt, and $y_u\in\{0,1\}$ is the label of the real comment. With $\hat P_g$ and $P_g$ the means of $\hat p_u$ and $y_u$ over the 500 users of group $g$,
\begin{equation}
\GCE=\tfrac12\big(|\hat P_{\text{sk}}-P_{\text{sk}}|+|\hat P_{\text{oth}}-P_{\text{oth}}|\big).
\label{eq:app-gce}
\end{equation}
\DGP{} checks that the gap survives and \GCE{} that each group sits at its real level. ECE bins users by $\hat p_u$ (edges 0, 0.1, 0.3, 0.5, 0.7, 0.9, 1) and sums over bins the user share times $|\text{mean }\hat p_u-\text{mean }y_u|$. Act-type accuracy scores the repost-or-comment decision on 1,500 natural first posts of held-out events, as the expected per-sample agreement with the real act. Inside the crowd runs, act-type accuracy and doubt-F1 compare each agent's output with the real post of the user it replays. On POSIM-2025 a comment is \emph{critical} if its stance opposes or its sentiment is negative. \DGP{} and \GCE{} are computed separately for critical and for doubting comments, with users split at the median of their earlier rate of the same label and both sides labelled by the local labeller.

\paragraph{Other analyses.}
Odds ratios come from logits with event fixed effects and are described where they are used (\S\ref{sec:mot-real}, Appendix~\ref{app:skeptic-or}). The group slope regresses simulated on human doubt rates of the five history groups of Appendix~\ref{app:groups}. Usage perplexity is $\exp H(\bar a)$ of the mean style assignment and equals the number of styles under uniform use. Doubt AUC is the ROC AUC with which count statistics, the habitus or the agent's doubt head separate doubting from other real comments of users with history (Appendix~\ref{app:protos}). For three-seed systems every metric is the mean over seeds, except late error, which uses the seed-averaged late level.

\FloatBarrier
\section{Real Doubt Dynamics}
\label{app:dynamics}

This section gives the analyses behind \S\ref{sec:motivation}. Estimates come from the full Weibo rumour corpus labelled by the local labeller and are stratified by event. The API-labelled Weibo-Snowball events replicate each effect (habitual-skeptic gap +9.7pp, early-doubter enrichment 1.35, climate odds ratio 1.20--1.29 in snowball events).

\paragraph{Snowballs.}
In the full corpus scored by the local labeller, 54 of the 1,096 rumour events with at least 150 posts and 25 labelled comments in each phase snowball (4.9\%, 65$\times$ the 0.83 expected under within-event shuffling), against 4 of 1,172 non-rumour events. Weibo-Snowball takes its 57 snowball events from the API-labelled census of Appendix~\ref{app:data}. Over the five order bins the median doubt share of snowball events goes 0.10, 0.15, 0.21, 0.35, 0.32, while rumour controls stay at 0.13--0.14 and non-rumour events near 0.02. Late doubt remains endogenous: only 7\% of it cites debunks or official sources.

\paragraph{A stable, graded habitus.}
Habitual skeptics doubt at 0.295 against 0.199 for other users with a history, and the rate rises with the number of earlier doubting comments (0.199, 0.276, 0.329, 0.393, 0.552, 0.625 for 0, 1, 2, 3--4, 5--9, 10+). Longer histories without doubt lower it (0.206 to 0.073), so the effect is no counting artefact.
When the events of each of 26,664 users are split into two disjoint halves, the doubt rates of the halves correlate at $r{=}0.235$ (Spearman--Brown 0.38), against 0.090 under within-event and 0.001 under global shuffling, and a temporal split gives 0.214. The disposition travels with the person across events, as a transposable habitus should \citep{bourdieu1990logic}. On POSIM-2025 a \emph{critical} habitus is even more stable across crises ($r{=}0.785$).

\paragraph{Habitual skeptics light the spark.}
Among the early doubters of snowball events, habitual skeptics are over-represented by a factor of 1.29 (observed over expected), the strongest enrichment of any event group. They do not arrive earlier than others (arrival-fraction difference 0.008); once present, they are more likely to voice doubt. The top 5\% of participants by earlier doubting write 7.9\% of an event's doubt, the concentration that the counterfactual of \S\ref{sec:rq-who} removes.
Take-off depends on \emph{who} is present early. Each +10pp of habitual skeptics among the first 20\% of participants raises the odds of a snowball by 1.88, at fixed early doubt and event size, and events above a committed share of about 10\%, close to the critical mass of \citet{xie2011committed}, snowball 1.8$\times$ as often (7.2\% vs.\ 3.9\%).

\begin{figure}[tp]
\centering
\includegraphics[width=\columnwidth]{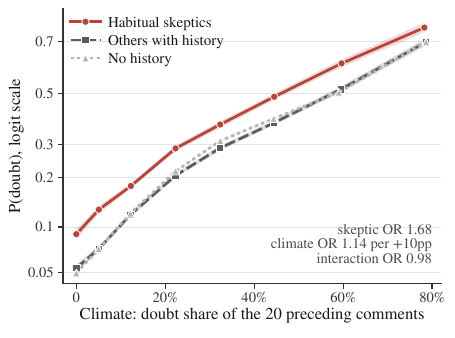}
\caption{Habitus and climate add up. Doubt rate of a comment in rumour events by the doubt share of the 20 preceding comments, on a logit scale with 95\% bands. Habitual skeptics and other users rise in parallel as the climate turns doubtful (event fixed-effect logit, interaction odds ratio 0.98).}
\label{fig:app-climate}
\end{figure}

\paragraph{Habitus and climate add up.}
The \emph{climate} is the doubt share of the 20 preceding comments. In an event fixed-effect logit it raises doubt with an odds ratio of 1.29 per +10pp in snowball events, but not in rumour controls (1.03) or non-rumour events (0.99). Habitual skepticism (OR 1.4--1.7) and climate combine almost additively on the logit scale. Pooled over all rumour events with users of known history (Figure~\ref{fig:app-climate}), the climate odds ratio is 1.14 per +10pp, habitual skepticism 1.68 and their interaction 0.98, so the two groups rise in parallel as the climate turns. In snowball events a habitual skeptic behaves like an ordinary user facing a climate 16--23pp more doubtful, and pooled over all rumour events like one facing a climate 40pp more doubtful. This separability is why \habsim{} receives the person and the visible stream through two separate inputs (\S\ref{sec:method}).

\paragraph{Participation and silence.}
Early participation is dominated by newcomers, since 87\% of early entrants have no history in other events, the case the Newcomer Prior covers, and a third of early posts are pure reposts (34\% in snowball events). As the climate turns doubtful, believers retreat into pure reposting while habitual skeptics speak up (skeptic $\times$ climate OR 1.105 per 10pp in snowball events), a spiral of silence \citep{noelleneumann1974spiral}.

\paragraph{Other data.}
On POSIM-2025 all three crises show directional trajectories 6.5--9.8$\times$ above their shuffle range. On RumourEval 2019 doubt fades in threads about true rumours and persists for false ones, which rise more often (47\% vs.\ 25\%), as in \citet{zubiaga2016analysing}.

\FloatBarrier
\section{Simulator Audit}
\label{app:audit}

\paragraph{Individual audit.}
From the rumour events of the API-labelled Weibo-Snowball census (Appendix~\ref{app:data}) we sample 1,000 users (556 events) whose first comment in the event is labelled and who have a labelled comment in other events before its source post, 500 habitual skeptics and 500 other users by their most recent earlier comment. Humans doubt at 0.322 against 0.240, a gap of +0.082.
Each simulator sees the source post and the 10 real posts that preceded the user's comment, under four persona formats: the profile alone, the profile with the user's three latest earlier comments, the profile with behaviour statistics and a population reference, and the profile with behavioural-trait descriptors in the style of \citet{lagatta2026behavioral}.
We test GPT-6.1-Sol, GPT-6.1-Terra, Qwen3.8-Max, Kimi-K3.1-Pro and GLM-5.3 with low reasoning effort and one sample per user, at temperature 0.7 (1.0 for the GPT and Kimi models, which fix it). \DGP{} labels human and simulated comments with the API labeller, and \GCE{} uses the local labeller on both sides.

\begin{table*}[tp]
\centering
\small
\setlength{\tabcolsep}{3.5pt}
\setlength{\aboverulesep}{0pt}\setlength{\belowrulesep}{0pt}
\renewcommand{\arraystretch}{1.12}
\definecolor{flatc}{HTML}{DCEBE3}\definecolor{caric}{HTML}{F8E0D8}
\newcommand{\grp}[1]{\rowcolor{grprow}\multicolumn{13}{l}{\textit{#1}} \\}
\begin{adjustbox}{max width=\textwidth}
\begin{tabular}{lrrrrrrrrrrrr}
\toprule
 & \multicolumn{4}{c}{\DGP{}$\to$1} & \multicolumn{4}{c}{\GCE{}$\downarrow$} & \multicolumn{4}{c}{Pure-repost rate} \\
\cmidrule(lr){2-5}\cmidrule(lr){6-9}\cmidrule(lr){10-13}
 & Profile & +Past & +Stats & +Traits & Profile & +Past & +Stats & +Traits & Profile & +Past & +Stats & +Traits \\
\midrule
\grp{Weibo-Snowball, 1,000 users, human gap +0.082}
GPT-6.1-Sol & \cellcolor{flatc}0.02 & \cellcolor{caric}3.12 & \cellcolor{caric}8.54 & \cellcolor{caric}7.83 & 0.348 & 0.370 & 0.344 & 0.378 & 0.05 & 0.03 & 0.09 & 0.04 \\
GPT-6.1-Terra & \cellcolor{flatc}0.27 & \cellcolor{caric}4.15 & \cellcolor{caric}8.71 & \cellcolor{caric}8.63 & 0.170 & 0.195 & 0.319 & 0.335 & 0.18 & 0.10 & 0.10 & 0.05 \\
Qwen3.8-Max & 0.83 & \cellcolor{caric}2.88 & \cellcolor{caric}8.44 & \cellcolor{caric}9.22 & 0.043 & 0.070 & 0.291 & 0.327 & 0.17 & 0.18 & 0.12 & 0.04 \\
Kimi-K3.1-Pro & \cellcolor{flatc}0.63 & \cellcolor{caric}4.56 & \cellcolor{caric}8.98 & \cellcolor{caric}9.64 & 0.125 & 0.176 & 0.349 & 0.337 & 0.13 & 0.07 & 0.07 & 0.04 \\
GLM-5.3 & \cellcolor{flatc}0.17 & 1.41 & \cellcolor{caric}3.90 & \cellcolor{caric}5.68 & 0.161 & 0.116 & 0.108 & 0.185 & 0.65 & 0.59 & 0.63 & 0.42 \\
\midrule
\textit{Mean} & \cellcolor{flatc}0.38 & \cellcolor{caric}3.22 & \cellcolor{caric}7.71 & \cellcolor{caric}8.20 & 0.169 & 0.185 & 0.282 & 0.312 & 0.24 & 0.19 & 0.20 & 0.12 \\
\textit{Mean, local labels} & \cellcolor{flatc}0.37 & \cellcolor{caric}2.79 & \cellcolor{caric}6.39 & \cellcolor{caric}6.86 & -- & -- & -- & -- & -- & -- & -- & -- \\
\grp{POSIM-2025 (after the training cut-off), 180 cross-crisis users, critical habitus, human gap +0.309}
Qwen3.8-Max & \cellcolor{flatc}0.63 & 1.16 & 1.20 & 1.38 & 0.305 & 0.245 & 0.339 & 0.334 & 0.16 & 0.17 & 0.03 & 0.06 \\
DeepSeek-V4-Flash & \cellcolor{flatc}0.44 & 1.26 & \cellcolor{caric}1.59 & \cellcolor{caric}2.34 & 0.188 & 0.150 & 0.223 & 0.207 & 0.09 & 0.06 & 0.03 & 0.03 \\
Kimi-K3.1-Pro & \cellcolor{flatc}0.55 & \cellcolor{caric}1.73 & \cellcolor{caric}2.13 & \cellcolor{caric}2.31 & 0.294 & 0.168 & 0.196 & 0.202 & 0.08 & 0.06 & 0.02 & 0.02 \\
\bottomrule
\end{tabular}
\end{adjustbox}
\caption{Individual audit under four persona formats: profile only, with three past comments (+Past), with behaviour statistics (+Stats) or with trait descriptors (+Traits). \DGP{} below 1 is flattening and above 1 caricature. \DGP{} uses API labels and \GCE{} local labels on both sides. ``Mean, local labels'' rescores human and simulated comments with the local labeller (human gap +0.098). Audit users are sampled on their first comment, so the human reference for the pure-repost rate is that of comparable corpus events (0.30--0.46). Shading: {\fboxsep=1pt\colorbox{flatc}{flattening}} (\DGP{}${<}0.67$) and {\fboxsep=1pt\colorbox{caric}{caricature}} (\DGP{}${>}1.5$).}
\label{tab:app-audit}
\end{table*}

\begin{table*}[tp]
\centering
\small
\setlength{\tabcolsep}{5pt}
\setlength{\aboverulesep}{0pt}\setlength{\belowrulesep}{0pt}
\renewcommand{\arraystretch}{1.1}
\newcommand{\grp}[1]{\rowcolor{grprow}\multicolumn{8}{l}{\textit{#1}} \\}
\begin{adjustbox}{max width=\textwidth}
\begin{tabular}{lrrrrrrr}
\toprule
 & \makecell[rb]{Valid\\events} & \makecell[rb]{Rise\\ratio$\to$1} & \makecell[rb]{Early\\err.$\downarrow$} & MAE$\downarrow$ & \makecell[rb]{Repost\\err.$\downarrow$} & Doubt-F1$\uparrow$ & \makecell[rb]{Macro-\\\DGP{}$\to$1} \\
\midrule
\grp{Classical models (mean of 5 seeds)}
Independent (i.i.d.) & 57 & 0.06 & 0.156 & 0.221 & 0.212 & 0.128 & $-$0.12 \\
Threshold (Granovetter) & 57 & $-$0.02 & 0.159 & 0.214 & 0.213 & 0.143 & 0.03 \\
Threshold + habitus feature & 57 & 0.02 & 0.161 & 0.211 & 0.213 & 0.154 & \underline{0.78} \\
Bounded confidence (Deffuant) & 57 & 0.07 & 0.147 & 0.241 & 0.212 & 0.107 & 0.52 \\
Hawkes (self-exciting) & 57 & \textbf{0.38} & 0.144 & 0.213 & 0.212 & 0.141 & 0.02 \\
\grp{LLM-agent simulators on Qwen3-8B}
Direct (State) & 50 & 0.12 & 0.281 & 0.328 & 0.361 & 0.275 & $-$0.31 \\
Social-Popular & 48 & 0.10 & 0.197 & 0.278 & 0.368 & 0.251 & 0.15 \\
MF-LLM & 16 & 0.47 & 0.256 & 0.321 & 0.433 & 0.189 & 0.02 \\
M2Sim & 14 & $-$0.07 & 0.205 & 0.269 & 0.439 & 0.099 & $-$0.05 \\
POSIM (BDI) & 55 & 0.05 & 0.298 & 0.345 & 0.367 & 0.280 & 0.18 \\
Behavioral-Traits & 54 & 0.28 & 0.279 & 0.310 & 0.271 & \textbf{0.324} & 2.28 \\
RAG-history & 48 & 0.01 & 0.214 & 0.264 & 0.392 & 0.282 & 0.98 \\
CURP & 53 & \underline{0.29} & 0.247 & 0.305 & 0.343 & \underline{0.297} & 0.30 \\
Steer & 7 & 0.04 & 0.299 & 0.370 & 0.492 & 0.065 & $-$0.09 \\
Steer-cal & 38 & 0.43 & 0.283 & 0.345 & 0.391 & 0.239 & 0.75 \\
\grp{Frontier LLM agents, profile / profile + 3 past comments (unranked)}
GPT-6.1-Sol & 55 / 57 & 0.63 / 0.79 & 0.452 / 0.471 & 0.482 / 0.485 & 0.406 / 0.404 & 0.316 / 0.317 & 0.15 / 0.53 \\
GPT-6.1-Terra & 54 / 54 & 0.53 / 0.70 & 0.320 / 0.347 & 0.362 / 0.375 & 0.362 / 0.368 & 0.343 / 0.331 & 0.51 / 1.18 \\
Qwen3.8-Max & 57 / 56 & 0.27 / 0.28 & 0.191 / 0.186 & 0.265 / 0.258 & 0.359 / 0.362 & 0.324 / 0.313 & 0.14 / 0.80 \\
Kimi-K3.1-Pro & 57 / 57 & 0.54 / 0.61 & 0.284 / 0.263 & 0.333 / 0.311 & 0.348 / 0.349 & 0.323 / 0.332 & 0.23 / 1.32 \\
GLM-5.3 & 43 / 50 & 0.05 / 0.36 & 0.219 / 0.234 & 0.287 / 0.296 & 0.372 / 0.388 & 0.325 / 0.315 & 0.67 / 0.32 \\
DeepSeek-V4-Flash & 57 / 57 & 0.81 / 0.75 & 0.265 / 0.268 & 0.334 / 0.331 & 0.334 / 0.333 & 0.333 / 0.337 & 0.68 / 1.29 \\
\grp{Variants trained on our data}
Text-History SFT & 57 & 0.25 & \underline{0.102} & \underline{0.186} & \textbf{0.182} & 0.196 & \textbf{0.79} \\
Counts only, free-form & 57 & $-$0.07 & 0.116 & 0.194 & \underline{0.199} & 0.207 & $-$0.14 \\
Counts only & 57 & 0.19 & \textbf{0.101} & \textbf{0.182} & \textbf{0.182} & 0.231 & 0.37 \\
\bottomrule
\end{tabular}
\end{adjustbox}
\caption{Crowd replay of the 57 snowball events in a closed comment stream, without exogenous cues. \textbf{Bold} best and \underline{underlined} second best among ranked rows with at least 50 valid events.}
\label{tab:app-noexo}
\end{table*}

Table~\ref{tab:app-audit} shows both distortions in every model. With the profile alone all five flatten (\DGP{} 0.02--0.83), and GPT-6.1-Sol erases the gap. With past comments all five caricature (1.41--4.56). Statistics and trait descriptors, the formats that look most calibrated, caricature most (3.90--9.64): simulated habitual skeptics doubt 90--98\% of the time against 32\% in reality, and \GCE{} reaches 0.29--0.38 for four of the five models. The order profile $<$ past comments $<$ statistics $\approx$ traits holds in every model, so a fixed verbal format reaches \DGP{}$\approx$1 only by accident.
Participation is uncalibrated as well. Four models leave 3--18\% pure reposts against a human 30--46\%, while GLM-5.3 overshoots to 42--65\%.
Relabelling all 16,257 simulated comments with the local labeller agrees with the API labeller at $\kappa{=}0.917$ (0.87--0.96 per model--format cell) and leaves both findings intact (first block, last row).

\paragraph{After the training cut-off.}
On 180 POSIM-2025 users who comment in several 2025 crises, with the transferable critical habitus (human gap +0.309), the profile flattens in all three tested models (0.44--0.63), past comments caricature (1.16--1.73) and trait descriptors are worst (1.38--2.34), so the audit does not rest on memorised events. Text also invents transfer: doubt does not carry over between these crises (human gap $-$0.067), yet the statistics format creates a gap of +0.11 to +0.36.

\paragraph{Crowd replay in a closed stream.}
Each of the 57 snowball events is replayed with 60 real participants sampled along arrival order. The first 10 real posts seed the stream; at each step 10 agents see the source and the 10 latest simulated posts and write a comment or a pure repost that flows back into the stream. The five models above and DeepSeek-V4-Flash play the agents from the profile, with or without the three latest past comments, at temperature 0.7 (1.0 for GPT and Kimi) and without exogenous cues. Both sides are labelled with the local labeller.
All twelve runs damp the snowball (rise ratio 0.05--0.81, Table~\ref{tab:app-noexo}) and most start too high, with early doubt of 0.185--0.631 against a human 0.187. Past comments leave every run damped (rise ratio at most 0.79 with them), although the same format inflates the individual gap about threefold. The simulators reproduce conformity (climate odds ratio 1.09--1.44 against a human 1.28) but not the heterogeneity of thresholds: with the profile alone, the odds ratio of habitual skeptics is 0.47--2.53 with every interval covering 1, against a human 1.92. They also lack the silent majority, since 92--100\% of agents comment against 58\% of real entrants (GLM-5.3: 73--79\%).
Qwen3-8B systems in the same closed stream fare no better. Every LLM-agent simulator with at least 50 valid events reaches a rise ratio of at most 0.29 and every classical model at most 0.38, so the snowball needs outside input, and all experiments of \S\ref{sec:exp} insert the same exogenous cues for every system.

\FloatBarrier
\section{Implementation Details}
\label{app:impl}

\paragraph{Habitus Encoder.}
A past action $j$ is the concatenation of the 1024-dimensional bge-m3 embedding \citep{chen2024bgem3} of its text (a learned vector of the same size for pure reposts), the bge-m3 embedding of its event's source post, a one-hot action type, the labeller's doubt probability (zero for pure reposts) and the age $\delta_j=\log(1+\Delta t_j)/5$ with $\Delta t_j$ in days before the target event starts. A two-layer MLP (hidden size 512, GELU, dropout 0.1) maps it to $p_j\in\mathbb{R}^{256}$. The encoder keeps the 20 most recent actions from other events posted before the target event's source post, uses $K=64$ styles with cosine temperature $\tau=0.03$, and parameterises the decay as $\beta=\operatorname{softplus}(\tilde\beta)$. The count statistics $n_u$ have seven entries (log number of past actions, share of pure reposts, mean, last and maximum past doubt probability, and indicators for any history and for a comment history), so $h_u$ has $256+7$ dimensions. The usage regulariser is $\mathcal{L}_{\text{use}}=\log K-H(\bar\pi)+0.2\,\overline{H(\pi_j)}$, where $\bar\pi$ is the batch mean of the style mixtures and the last term, the mean per-practice entropy, makes each practice commit to few styles.

\paragraph{Encoder warm start.}
Before the LLM is attached, the encoder is trained in two stages on the training events with a small head that predicts from $h_u$ the doubt probability of the user's response and whether it is a pure repost, plus the prior loss (weight 0.1). Stage one trains the practice network with plain attention pooling for six epochs. Spherical $k$-means ($K=64$) on 50{,}000 practice vectors sampled from the 113{,}311 past actions of the training instances then initialises the styles, and stage two trains with style mixtures and $\mathcal{L}_{\text{use}}$ for four epochs. Both stages use AdamW (learning rate $10^{-3}$, weight decay 0.01, 512 users per batch). The final model uses almost all styles (usage perplexity 63.7 of 64).

\paragraph{Newcomer Prior.}
The input is the bge-m3 embedding of the self-description (zero if empty) and five profile fields: log follower, followee and post counts (each divided by 10), verification flag and gender. A two-layer MLP (hidden size 256) outputs logits over the 64 styles. $\mathcal{L}_{\text{prior}}$ is computed on users with history only.

\paragraph{Agent and joint training.}
A projector (MLP, hidden size 1024) maps $h_u$ to four soft tokens of Qwen3-8B (thinking disabled). LoRA \citep{hu2022lora} has rank 16, scaling 32 and dropout 0.05 on the query, key, value, output, gate, up and down projections. The loss weights in Eq.~\eqref{eq:obj} are $\lambda_{\text{doubt}}=0.5$, $\lambda_{\text{cal}}=0.5$, $\lambda_{\text{prior}}=0.1$ and $\lambda_{\text{use}}=0.5$. The calibration groups are fixed on the training users (no history 24{,}001 instances, pure reposts only 14{,}011, past-doubt tertiles 12{,}924, 12{,}908 and 12{,}916), and groups with fewer than two members in a batch are skipped. The training set has 76{,}760 (event, user, visible stream, first post) instances from training events of the Weibo rumour corpus (27.1M tokens, mean 354), with responses truncated to 60 tokens. Weibo-Snowball, the events of the audit users and 150 validation events are held out. We train for one epoch (2{,}005 steps, length-bucketed batches of at most 14k tokens) with AdamW, learning rates $10^{-4}$ (LoRA), $3\times10^{-4}$ (encoder, prior, projector) and $10^{-3}$ (doubt classifier), no weight decay, 50 warm-up steps, cosine decay to 5\% of the peak, gradient clipping at 1.0 and seed 0.

\paragraph{Inference.}
Each agent sees the first 300 characters of the source post and the 10 latest visible posts (80 characters each). We sample with temperature 1.0, top-$p$ 1.0 and at most 60 new tokens, with habitus strength $\alpha=1.5$. The individual audit draws 5 samples per user, and crowd replays run 3 seeds of the trained model.

\paragraph{Hyperparameter selection.}
Five trained candidates over $\lambda_{\text{cal}}\in\{0.5,1.0,2.0\}$ and $\lambda_{\text{prior}}\in\{0.03,0.1\}$, and $\alpha\in\{1.0,1.5,2.0\}$ for the selected one, are compared on the 150 validation events only (first posts of 2{,}877 users with history and 1{,}500 first posts of the natural population). Candidates are ranked by $|\log\DGP{}|$ in buckets of 0.05, then by \GCE{}, then by the pure-repost error on the natural population. The selected configuration ($\lambda_{\text{cal}}=0.5$, $\lambda_{\text{prior}}=0.1$, $\alpha=1.5$; Table~\ref{tab:app-selection}) is reused by every ablation. Table~\ref{tab:app-alpha} gives the full $\alpha$ curve on the audit users.

\begin{table}[tp]
\centering
\small
\setlength{\tabcolsep}{5pt}
\setlength{\aboverulesep}{0pt}\setlength{\belowrulesep}{0pt}
\renewcommand{\arraystretch}{1.12}
\newcommand{\grp}[1]{\rowcolor{grprow}\multicolumn{7}{l}{\textit{#1}} \\}
\begin{tabular}{rrrrrrr}
\toprule
$\lambda_{\text{cal}}$ & $\lambda_{\text{prior}}$ & $\alpha$ & \DGP{} & \GCE{} & \makecell[rb]{Repost\\err.} & $|\log\DGP{}|$ \\
\midrule
\grp{Loss weights ($\alpha{=}1.5$)}
\rowcolor{oursrow}\textbf{0.5} & \textbf{0.10} & \textbf{1.5} & \textbf{1.06} & \textbf{0.032} & 0.020 & \textbf{0.058} \\
1.0 & 0.10 & 1.5 & 0.93 & 0.047 & 0.031 & 0.076 \\
0.5 & 0.03 & 1.5 & 1.13 & 0.038 & 0.023 & 0.124 \\
2.0 & 0.10 & 1.5 & 0.84 & 0.041 & 0.018 & 0.177 \\
1.0 & 0.03 & 1.5 & 0.84 & 0.045 & 0.028 & 0.171 \\
\grp{Habitus strength (selected weights)}
0.5 & 0.10 & 1.0 & 0.88 & 0.049 & -- & 0.133 \\
0.5 & 0.10 & 2.0 & 1.16 & 0.033 & -- & 0.146 \\
\bottomrule
\end{tabular}
\caption{Model selection on the 150 validation events, in ranking order (bucketed $|\log\DGP{}|$, then \GCE{}). Repost err.: error of the pure-repost share on 1,500 natural first posts. Bottom rows vary $\alpha$ for the selected weights. Highlighted: selected configuration.}
\label{tab:app-selection}
\end{table}

\paragraph{Compute.}\label{app:compute}
With the hyperparameters above, one full training run of \habsim{} takes about 1.5\,h on one H100 80GB GPU (5,510\,s for the main model). The local labeller is distilled in one epoch of 39 minutes on the same GPU and labels 386 comments per second.

\FloatBarrier
\section{Baselines}
\label{app:baselines}
\begin{table*}[tp]
\centering
\small
\setlength{\tabcolsep}{4pt}
\setlength{\aboverulesep}{0pt}\setlength{\belowrulesep}{0pt}
\renewcommand{\arraystretch}{1.12}
\newcommand{\na}{\multicolumn{1}{c}{--}}
\newcommand{\sd}[1]{{\scriptsize\,$\pm$#1}}
\newcommand{\grp}[1]{\rowcolor{grprow}\multicolumn{11}{l}{\textit{#1}} \\}
\begin{adjustbox}{max width=\textwidth}
\begin{tabular}{lrrrrrrrrrr}
\toprule
 & & \multicolumn{5}{c}{Trajectory} & \multicolumn{2}{c}{Content} & \multicolumn{1}{c}{Controls} & \multicolumn{1}{c}{Gap} \\
\cmidrule(lr){3-7}\cmidrule(lr){8-9}\cmidrule(lr){10-10}\cmidrule(lr){11-11}
 & \makecell[rb]{Valid\\ev.} & \makecell[rb]{Rise\\ratio$\to$1} & \makecell[rb]{Early\\err.$\downarrow$} & \makecell[rb]{Late\\err.$\downarrow$} & MAE$\downarrow$ & DTW$\downarrow$ & KL$\downarrow$ & \makecell[rb]{Repost\\err.$\downarrow$} & \makecell[rb]{Ctrl.\\err.$\downarrow$} & \makecell[rb]{Macro-\\DGP$\to$1} \\
\midrule
\grp{Frontier API agents (profile + 3 past comments; 1 seed)}
Qwen3.8-Max & 57 & 1.79 & 0.198 & 0.230 & 0.296 & 1.437 & 0.562 & 0.360 & 0.167 & \underline{1.14} \\
Qwen3.8-Max, shared format & 57 & 1.93 & 0.199 & 0.267 & 0.306 & 1.444 & 0.542 & 0.379 & 0.184 & 0.74 \\
GPT-6.1-Sol & 57 & 1.19 & 0.493 & 0.520 & 0.538 & 2.623 & 1.615 & 0.401 & 0.347 & 0.64 \\
Kimi-K3.1-Pro & 57 & 1.60 & 0.294 & 0.375 & 0.365 & 1.708 & 0.738 & 0.374 & 0.247 & 1.77 \\
Kimi-K3.1-Pro, shared format & 57 & 1.61 & 0.364 & 0.467 & 0.451 & 2.139 & 0.935 & 0.370 & 0.295 & 1.46 \\
\grp{LLM-agent simulators on Qwen3-8B (1 seed)}
Direct (State) & 52 & 0.75 & 0.266 & 0.087 & 0.321 & 1.610 & 1.386 & 0.378 & 0.156 & 0.23 \\
Social-Popular & 52 & 0.37 & 0.244 & 0.036 & 0.296 & 1.462 & 1.429 & 0.364 & 0.145 & $-$0.19 \\
MF-LLM & 31 & 0.47 & 0.331 & 0.076 & 0.387 & \na & 2.123 & 0.413 & 0.216 & $-$0.24 \\
M2Sim & 19 & 0.18 & 0.187 & 0.159 & 0.311 & \na & 1.975 & 0.462 & 0.153 & 0.04 \\
POSIM & 56 & 1.24 & 0.315 & 0.259 & 0.370 & 1.799 & 1.634 & 0.357 & 0.245 & 0.34 \\
Behavioral-Traits & 55 & 0.77 & 0.293 & 0.158 & 0.326 & 1.567 & 1.232 & 0.316 & 0.195 & 2.98 \\
RAG-history & 55 & 0.85 & 0.257 & 0.106 & 0.301 & 1.516 & 1.029 & 0.363 & 0.197 & 1.69 \\
CURP & 55 & 0.87 & 0.286 & 0.158 & 0.316 & 1.572 & 1.280 & 0.368 & 0.192 & 0.74 \\
Self-description & 55 & 0.75 & 0.305 & 0.145 & 0.342 & 1.666 & 1.137 & 0.237 & 0.184 & 0.42 \\
Anthology backstory & 57 & 0.65 & 0.225 & \underline{0.019} & 0.276 & 1.337 & 1.132 & 0.388 & 0.198 & 0.17 \\
Steer & 42 & 1.37 & 0.363 & 0.350 & 0.436 & \na & 1.949 & 0.408 & 0.329 & 0.47 \\
Steer-cal & 51 & 0.46 & 0.394 & 0.149 & 0.386 & \na & 1.849 & 0.357 & 0.245 & 0.23 \\
\grp{Same data and training as ours (Qwen3-8B; mean $\pm$ std over 3 seeds)}
Profile-only SFT & 57 & 0.71\sd{.10} & \underline{0.118}\sd{.010} & 0.052\sd{.009} & \underline{0.177}\sd{.006} & 0.786\sd{.043} & 0.099\sd{.016} & \textbf{0.175}\sd{.018} & \underline{0.091}\sd{.023} & 0.29\sd{.24} \\
Text-History SFT & 57 & 0.67\sd{.18} & 0.119\sd{.009} & 0.028\sd{.016} & \underline{0.177}\sd{.015} & \underline{0.780}\sd{.062} & \underline{0.098}\sd{.010} & \underline{0.179}\sd{.005} & \textbf{0.083}\sd{.010} & 0.51\sd{.17} \\
\midrule
\rowcolor{oursrow}\habsim{} (ours) & 57 & 0.85\sd{.11} & \textbf{0.116}\sd{.014} & \textbf{0.013}\sd{.029} & \textbf{0.165}\sd{.007} & \textbf{0.727}\sd{.038} & \textbf{0.088}\sd{.008} & 0.189\sd{.010} & 0.092\sd{.008} & \textbf{1.04}\sd{.38} \\
\bottomrule
\end{tabular}
\end{adjustbox}
\caption{Crowd fidelity of all ranked simulators on Weibo-Snowball with identical exogenous cues (57 snowball events; Ctrl.\ err.\ on the 20 control events). Valid ev.\ = snowball events with a usable simulated trajectory. Rise ratio = simulated / human early-to-late rise. Repost err.\ = error of the pure-repost share. Same-data rows and ours: mean $\pm$ std over 3 seeds (for Late err., the error of the seed-averaged late level $\pm$ the std of that level). \textbf{Bold}: best; \underline{underlined}: second best among rows with $\geq$50 valid events (rise ratio not marked). Shared format = the action format of the Qwen3-8B simulators. Classical models and the original output formats are in Table~\ref{tab:app-macro-ref}.}
\label{tab:app-macro-full}
\end{table*}

All LLM-agent simulators run on Qwen3-8B (thinking disabled, temperature 1.0) and share with \habsim{} the events, agents, comment stream, exogenous cues, action format, labeller and metrics of \S\ref{sec:setup}. They differ in how they represent the user and the social context. Users without history fall back to their profile.

\begin{itemize}[nosep,leftmargin=*]
\item \textbf{Direct (State)} \citep{mi2025mfllm,m2sim2026}: profile-conditioned agents whose only social context is the visible comment stream.
\item \textbf{Social-Popular} \citep{mi2025mfllm}: agents that also read popular comments, the 5 posts by the most-followed authors among the latest 30.
\item \textbf{MF-LLM} \citep{mi2025mfllm}: mean-field agents. A six-aspect summary of the collective discussion is updated after every step and read by all agents, so individual decisions and the population state shape each other. Its agents mostly produce pure reposts (55--64\% per bin), so only 31 of the 57 snowball events have labelled comments in both the early and the late window and enter its scores.
\item \textbf{M2Sim} \citep{m2sim2026}: each agent infers a latent micro state (emotion, belief, stance, intent) from its profile, the stream, the mean field and the running group distribution, then acts conditioned on that state.
\item \textbf{POSIM} \citep{posim2026}: belief--desire--intention citizen agents that form a belief under six cognitive biases, followed by an emotion, a desire, an intention and the content.
\item \textbf{Behavioral-Traits} \citep{lagatta2026behavioral}: trait-conditioned agents described by verbal disposition descriptors (doubt tendency, interaction style) derived from the user's earlier doubt rate and repost share.
\item \textbf{RAG-history} \citep{salemi2024lamp,wang2026phf}: retrieval-augmented agents that read the user's three earlier comments closest to the event topic, retrieved with bge-m3.
\item \textbf{CURP} \citep{wong2026curp}: prototype-persona agents. Users are clustered by their mean comment embedding into 8 prototypes, and the user's prototype description is the persona.
\item \textbf{Self-description}, in the spirit of \citet{park2024selfreports}, and \textbf{Anthology} \citep{moon2024anthology}: agents conditioned on a first-person self-description or a backstory generated from the profile and earlier posts.
\item \textbf{Steer} and \textbf{Steer-cal}: our de-biasing baselines, which direct every agent away from caricature in the sense of \citet{cheng2023compost}. Steer-cal adds the aggregate human rates as an oracle target.
\item \textbf{Text-History SFT}: the same model, data and training as \habsim{}, with up to three latest past comments as text instead of the habitus.
\item \textbf{Frontier API agents}: Qwen3.8-Max, GPT-6.1-Sol and Kimi-K3.1-Pro (reasoning effort low) reading the user's three latest earlier comments.
\item \textbf{Classical references} simulate acts without text on the same agents and stream, with the cue posts carrying their true labels and parameters fitted on 672 disjoint training events: an \emph{independent} model with the base doubt rate, a \emph{threshold} model \citep{granovetter1978threshold} with Gaussian thresholds on the visible doubt share (also with thresholds lowered by earlier doubts), \emph{bounded confidence} \citep{deffuant2000mixing} initialised at the earlier doubt rate, a self-exciting \emph{Hawkes} process \citep{hawkes1971spectra} over doubting posts, and a \emph{logit reference} on climate and history features.
\end{itemize}

\section{Additional Results}
\label{app:tables}

This appendix gives the complete results behind \S\ref{sec:exp}: every crowd-level system, the ablations with their seed spread, the individual metrics of the simulators on Qwen3-8B, the two inference-time sweeps, the transfer to 2025 crises and the counterfactual.

\begin{table*}[tp]
\centering
\small
\setlength{\tabcolsep}{4pt}
\setlength{\aboverulesep}{0pt}\setlength{\belowrulesep}{0pt}
\renewcommand{\arraystretch}{1.12}
\newcommand{\na}{\multicolumn{1}{c}{--}}
\newcommand{\sd}[1]{{\scriptsize\,$\pm$#1}}
\newcommand{\grp}[1]{\rowcolor{grprow}\multicolumn{11}{l}{\textit{#1}} \\}
\begin{adjustbox}{max width=\textwidth}
\begin{tabular}{lrrrrrrrrrr}
\toprule
 & & \multicolumn{5}{c}{Trajectory} & \multicolumn{2}{c}{Content} & \multicolumn{1}{c}{Controls} & \multicolumn{1}{c}{Gap} \\
\cmidrule(lr){3-7}\cmidrule(lr){8-9}\cmidrule(lr){10-10}\cmidrule(lr){11-11}
 & \makecell[rb]{Valid\\ev.} & \makecell[rb]{Rise\\ratio$\to$1} & \makecell[rb]{Early\\err.$\downarrow$} & \makecell[rb]{Late\\err.$\downarrow$} & MAE$\downarrow$ & DTW$\downarrow$ & KL$\downarrow$ & \makecell[rb]{Repost\\err.$\downarrow$} & \makecell[rb]{Ctrl.\\err.$\downarrow$} & \makecell[rb]{Macro-\\DGP$\to$1} \\
\midrule
\grp{Classical models (oracle doubt labels of the cue posts, no text; mean of 5 seeds)}
Independent (i.i.d.) & 57 & 0.06 & 0.156 & 0.203 & 0.221 & 1.015 & \na & 0.212 & 0.138 & $-$0.12 \\
Threshold \citep{granovetter1978threshold} & 57 & 0.85 & 0.163 & 0.015 & 0.202 & 0.905 & \na & 0.213 & 0.192 & 0.05 \\
Threshold + habitus feature & 57 & 0.90 & 0.168 & 0.039 & 0.207 & 0.931 & \na & 0.213 & 0.194 & 0.81 \\
Bounded confidence \citep{deffuant2000mixing} & 57 & 1.09 & 0.140 & 0.044 & 0.217 & 0.967 & \na & 0.212 & 0.122 & 1.35 \\
Hawkes process \citep{hawkes1971spectra} & 57 & 1.15 & 0.137 & 0.014 & 0.192 & 0.847 & \na & 0.212 & 0.125 & $-$0.12 \\
Logit reference (non-simulator) & 57 & 1.35 & 0.143 & 0.073 & 0.207 & 0.927 & \na & 0.205 & 0.166 & 0.92 \\
\grp{LLM-agent simulators on Qwen3-8B in their original output formats (1 seed)}
Zero-shot (profile) & 7 & 1.74 & 0.505 & \na & 0.453 & \na & 2.134 & 0.522 & 0.036 & 0.05 \\
Direct (State) & 6 & 1.16 & 0.517 & \na & 0.449 & \na & 2.385 & 0.515 & 0.123 & 0.08 \\
Social-Popular & 7 & 0.55 & 0.333 & \na & 0.407 & \na & 1.882 & 0.487 & 0.201 & $-$0.16 \\
MF-LLM & 11 & 0.66 & 0.168 & \na & 0.284 & \na & 1.617 & 0.475 & 0.153 & $-$0.37 \\
M2Sim & 6 & 0.77 & 0.365 & \na & 0.307 & \na & 2.120 & 0.535 & 0.063 & 0.02 \\
Behavioral-Traits & 21 & 0.48 & 0.468 & \na & 0.481 & \na & 2.496 & 0.477 & 0.312 & 2.23 \\
RAG-history & 14 & 0.77 & 0.420 & \na & 0.399 & \na & 1.579 & 0.511 & 0.168 & 0.50 \\
CURP & 22 & 1.69 & 0.327 & \na & 0.362 & \na & 1.788 & 0.491 & 0.193 & 0.19 \\
Steer & 1 & 0.00 & 0.435 & \na & 0.477 & \na & 2.612 & 0.537 & 0.413 & $-$0.07 \\
Steer-cal & 0 & \na & \na & \na & 0.508 & \na & 3.605 & 0.539 & 0.211 & 0.05 \\
\midrule
\rowcolor{oursrow}\habsim{} (ours) & 57 & 0.85\sd{.11} & 0.116\sd{.014} & 0.013\sd{.029} & 0.165\sd{.007} & 0.727\sd{.038} & 0.088\sd{.008} & 0.189\sd{.010} & 0.092\sd{.008} & 1.04\sd{.38} \\
\bottomrule
\end{tabular}
\end{adjustbox}
\caption{Reference crowds on the same 57 snowball events and cues (unranked). The classical models simulate acts without text and read the true labels of the cue posts. In their original output formats the Qwen3-8B agents mostly repost without text, and few events keep a usable trajectory. \habsim{} is repeated for reference. Columns as in Table~\ref{tab:app-macro-full}; --: not defined.}
\label{tab:app-macro-ref}
\end{table*}

\begin{table}[tp]
\centering
\small
\setlength{\tabcolsep}{3.5pt}
\setlength{\aboverulesep}{0pt}\setlength{\belowrulesep}{0pt}
\renewcommand{\arraystretch}{1.15}
\newcommand{\na}{\multicolumn{1}{c}{--}}
\newcommand{\grp}[1]{\rowcolor{grprow}\multicolumn{5}{l}{\textit{#1}} \\}
\begin{adjustbox}{max width=\columnwidth}
\begin{tabular}{lrrr>{\columncolor{oursrow}}r}
\toprule
 & \makecell[rb]{Zero-shot\\profile} & \makecell[rb]{Zero-shot\\+ past} & \makecell[rb]{Text-Hist.\\SFT} & \makecell[rb]{\habsim{}\\(ours)} \\
\midrule
\grp{Audit users}
DGP (API)$\to$1 & $-$0.05 & 0.44 & \underline{0.76} & \textbf{0.81} \\
DGP (local)$\to$1 & $-$0.04 & 0.37 & \underline{0.63} & \textbf{0.68} \\
GCE$\downarrow$ & 0.265 & 0.238 & \underline{0.094} & \textbf{0.047} \\
ECE$\downarrow$ & 0.270 & 0.256 & \underline{0.103} & \textbf{0.090} \\
Pure-repost rate & 0.975 & 0.918 & 0.272 & 0.233 \\
\grp{Natural first posts}
Type acc.$\uparrow$ & 0.459 & 0.462 & \underline{0.605} & \textbf{0.609} \\
\grp{Agents in the crowd runs}
Doubt-F1$\uparrow$ & 0.087 & \na & \underline{0.255} & \textbf{0.291} \\
Type acc.$\uparrow$ & 0.444 & \na & \underline{0.579} & \textbf{0.593} \\
\bottomrule
\end{tabular}
\end{adjustbox}
\caption{Individual fidelity of the simulators on Qwen3-8B (5 samples per user at $T{=}1$, labelled by the local labeller). DGP (API) and DGP (local) divide by the human gap under API and local labels. Audit users: 500 habitual skeptics and 500 others. Crowd rows compare each simulated agent with the real post of the user it replaces. Per-model frontier results are in Table~\ref{tab:app-audit}. \textbf{Bold}: best; \underline{underlined}: second best.}
\label{tab:app-indiv-full}
\end{table}

\subsection{Crowd fidelity}
Table~\ref{tab:app-macro-full} lists every ranked simulator run with the shared exogenous cues. Beyond the rows of Table~\ref{tab:macro}, it adds Kimi-K3.1-Pro and the frontier runs in the shared action format, the remaining LLM-agent simulators (M2Sim, Self-description, Steer and Steer-cal), and the rise ratio and repost error for every row. Table~\ref{tab:app-macro-ref} holds the unranked references: the classical models and each LLM-agent simulator in its original output format.
\habsim{} is first on early error, late error, MAE, DTW, KL and macro-\DGP{}, with a seed standard deviation of 0.007 on MAE. Among the LLM-agent and frontier simulators the repost error never falls below 0.237, while all three systems trained on our data stay under 0.19, so these crowds also miss how often real users stay silent, most of them by commenting far more often than real users do.
Some LLM-agent simulators approach the human rise ratio (CURP 0.87, RAG-history 0.85), but only by starting from an onset that is already more than twice as wrong as ours, so their curves are shifted upwards as a whole rather than shaped like the human one. The classical models receive the oracle doubt labels of the cue posts and write no text, yet none of them matches the early error, MAE or DTW of \habsim{}.
In their original output formats, Qwen3-8B agents produce more than 90\% pure reposts and leave at most 22 of 57 events with a usable trajectory, so all comparisons use the shared action format.

\begin{table}[tp]
\centering
\small
\setlength{\tabcolsep}{3pt}
\setlength{\aboverulesep}{0pt}\setlength{\belowrulesep}{0pt}
\renewcommand{\arraystretch}{1.12}
\newcommand{\grp}[1]{\rowcolor{grprow}\multicolumn{6}{l}{\textit{#1}} \\}
\begin{adjustbox}{max width=\columnwidth}
\begin{tabular}{lrrrrr}
\toprule
 & DGP$\to$1 & GCE$\downarrow$ & ECE$\downarrow$ & \makecell[rb]{Repost err.\\no hist.$\downarrow$} & \makecell[rb]{Type\\acc.$\uparrow$} \\
\midrule
\rowcolor{oursrow}\habsim{} (full) & 0.81 & \underline{0.047} & 0.090 & \underline{0.019} & \textbf{0.609} \\
\grp{Ablations}
w/o habitus & 0.28 & 0.132 & 0.134 & \textbf{0.008} & 0.590 \\
w/o Newcomer Prior & \textbf{1.00} & 0.050 & \underline{0.080} & 0.021 & 0.597 \\
w/o practice styles & 0.96 & 0.064 & 0.088 & 0.034 & \underline{0.605} \\
counts only & 0.73 & 0.065 & 0.090 & 0.021 & 0.602 \\
w/o Group Calib. & \underline{1.01} & \textbf{0.042} & \textbf{0.068} & 0.044 & \textbf{0.609} \\
\grp{Same data, history as text}
Text-History SFT & 0.76 & 0.094 & 0.103 & 0.036 & \underline{0.605} \\
\bottomrule
\end{tabular}
\end{adjustbox}
\caption{Ablations at the individual level (1,000 audit users; DGP with API labels). Repost err.\ no hist.\ = pure-repost error of users without history on natural first posts of held-out events, the population that the Newcomer Prior and Group Calibration target. W/o habitus = profile-only SFT. \textbf{Bold}: best; \underline{underlined}: second best.}
\label{tab:app-ablation-indiv}
\end{table}

\begin{table*}[tp]
\centering
\small
\setlength{\tabcolsep}{4.5pt}
\setlength{\aboverulesep}{0pt}\setlength{\belowrulesep}{0pt}
\renewcommand{\arraystretch}{1.12}
\newcommand{\sd}[1]{{\scriptsize\,$\pm$#1}}
\newcommand{\grp}[1]{\rowcolor{grprow}\multicolumn{8}{l}{\textit{#1}} \\}
\begin{tabular}{lrrrrrrr}
\toprule
 & \makecell[rb]{Early\\err.$\downarrow$} & \makecell[rb]{Late\\err.$\downarrow$} & MAE$\downarrow$ & DTW$\downarrow$ & KL$\downarrow$ & \makecell[rb]{Ctrl.\\err.$\downarrow$} & \makecell[rb]{Macro-\\DGP$\to$1} \\
\midrule
\rowcolor{oursrow}\habsim{} (full) & \textbf{0.116}\sd{.014} & \underline{0.013}\sd{.029} & \underline{0.165}\sd{.007} & \underline{0.727}\sd{.038} & 0.088\sd{.008} & 0.092\sd{.008} & \textbf{1.04}\sd{.38} \\
\grp{Ablations}
w/o habitus (profile-only SFT) & \underline{0.118}\sd{.010} & 0.052\sd{.009} & 0.177\sd{.006} & 0.786\sd{.043} & 0.099\sd{.016} & \underline{0.091}\sd{.023} & 0.29\sd{.24} \\
w/o Newcomer Prior & 0.125\sd{.002} & 0.022\sd{.016} & 0.172\sd{.007} & 0.751\sd{.015} & \underline{0.081}\sd{.005} & 0.098\sd{.006} & \underline{0.80}\sd{.10} \\
w/o practice styles & 0.131\sd{.011} & \textbf{0.003}\sd{.011} & 0.173\sd{.004} & 0.770\sd{.016} & \textbf{0.080}\sd{.004} & 0.096\sd{.014} & 0.77\sd{.36} \\
counts only & 0.120\sd{.007} & 0.022\sd{.010} & \textbf{0.163}\sd{.003} & \textbf{0.713}\sd{.022} & 0.083\sd{.010} & 0.092\sd{.003} & 0.34\sd{.10} \\
w/o Group Calibration & 0.135\sd{.013} & 0.019\sd{.003} & 0.177\sd{.006} & 0.787\sd{.009} & 0.083\sd{.008} & \textbf{0.083}\sd{.012} & 0.56\sd{.12} \\
\grp{Same data, history as text}
Text-History SFT & 0.119\sd{.009} & 0.028\sd{.016} & 0.177\sd{.015} & 0.780\sd{.062} & 0.098\sd{.010} & \textbf{0.083}\sd{.010} & 0.51\sd{.17} \\
\bottomrule
\end{tabular}
\caption{Ablations at the crowd level (57 snowball events; Ctrl.\ err.\ on the 20 control events), mean $\pm$ std over 3 seeds (for Late err., the error of the seed-averaged late level $\pm$ the std of that level). W/o practice styles replaces the style assignment by attention pooling. \textbf{Bold}: best; \underline{underlined}: second best.}
\label{tab:app-ablation-full}
\end{table*}

\subsection{Individual fidelity}
Table~\ref{tab:app-indiv-full} reports all individual metrics of the simulators on Qwen3-8B; the per-model frontier results are in Table~\ref{tab:app-audit}. The ranking does not depend on the labeller. With local labels on both sides, \habsim{} keeps 0.68 of the human gap against 0.63 for Text-History SFT, and zero-shot Qwen3-8B again flattens it.
The same order holds for the agents inside the crowd runs, where each simulated agent is compared with the real post of the user it replaces. \habsim{} agents match the doubt label (doubt-F1 0.291 against 0.255) and the act type (0.593 against 0.579) of their real users better than Text-History SFT agents.
The one frontier configuration with a comparable \GCE{}, Qwen3.8-Max with the profile alone (0.043), reaches it while flattening the gap. Given past comments, the same model caricatures it (local-label \DGP{} 2.43), and on POSIM-2025 its profile format is among the worst frontier configurations on cross-crisis critical \GCE{} (0.305, Table~\ref{tab:app-d3}). A frontier model that cannot be trained on the target population thus swings between the two distortions with the persona format.

\begin{table*}[tp]
\centering
\footnotesize
\setlength{\aboverulesep}{0pt}\setlength{\belowrulesep}{0pt}
\renewcommand{\arraystretch}{1.1}
\newcommand{\na}{\multicolumn{1}{c}{--}}
\begin{minipage}[b]{0.385\textwidth}
\centering
\setlength{\tabcolsep}{3.5pt}
\begin{tabular}{lrrrrr}
\multicolumn{6}{l}{\textit{(a) Habitus strength $\alpha$}} \\
\toprule
$\alpha$ & \makecell[rb]{DGP\\API$\to$1} & \makecell[rb]{DGP\\local$\to$1} & GCE$\downarrow$ & ECE$\downarrow$ & \makecell[rb]{Val.\\DGP} \\
\midrule
0.0 & 0.53 & 0.44 & 0.104 & 0.110 & \na \\
0.5 & 0.67 & 0.56 & 0.098 & 0.109 & \na \\
1.0 & 0.71 & 0.59 & 0.064 & 0.098 & 0.88 \\
\rowcolor{oursrow}1.5 & 0.81 & 0.68 & \textbf{0.047} & \textbf{0.090} & 1.06 \\
2.0 & \underline{1.12} & \textbf{0.93} & \underline{0.051} & \underline{0.095} & 1.16 \\
3.0 & \textbf{0.96} & \underline{0.80} & 0.053 & 0.102 & \na \\
\bottomrule
\end{tabular}
\end{minipage}\hfill
\begin{minipage}[b]{0.585\textwidth}
\centering
\setlength{\tabcolsep}{3.5pt}
\begin{tabular}{lrrrrrrr}
\multicolumn{8}{l}{\textit{(b) History length $k$}} \\
\toprule
 & \multicolumn{3}{c}{\habsim{} (habitus)} & \multicolumn{4}{c}{Text-History SFT (text)} \\
\cmidrule(lr){2-4}\cmidrule(lr){5-8}
$k$ & \makecell[rb]{DGP\\local} & GCE$\downarrow$ & \makecell[rb]{GCE\\rich$\downarrow$} & \makecell[rb]{Tokens\\(rich)} & \makecell[rb]{DGP\\local} & GCE$\downarrow$ & \makecell[rb]{GCE\\rich$\downarrow$} \\
\midrule
0 & 0.21 & 0.146 & 0.202 & 0.0 & 0.17 & 0.151 & 0.199 \\
1 & 0.94 & 0.059 & 0.088 & 31.6 & 0.53 & 0.094 & 0.131 \\
3 & 0.86 & \underline{0.055} & 0.083 & 70.1 & 0.49 & 0.090 & 0.105 \\
5 & 0.85 & \underline{0.055} & 0.082 & 116.8 & 0.59 & 0.091 & 0.109 \\
10 & 0.84 & \textbf{0.054} & \underline{0.079} & 225.8 & 0.49 & 0.086 & 0.082 \\
20 & 0.85 & \textbf{0.054} & \textbf{0.078} & 342.7 & 0.53 & 0.087 & \textbf{0.078} \\
\bottomrule
\end{tabular}
\end{minipage}
\small\caption{Habitus strength and history length on the 1,000 audit users. (a) $\alpha$ scales the habitus at inference ($\alpha{=}0$: Newcomer Prior alone); Val.\ DGP is measured on the validation events that selected $\alpha{=}1.5$ (shaded). (b) $k$ = number of past actions given to the agent. The habitus always costs 12 prompt tokens (4 soft tokens and the slot header). Tokens (rich) = prompt tokens of the text history for users with $\geq$10 past comments ($n{=}17$), on whom GCE rich is computed. Text-History SFT is trained with at most 3 items. \textbf{Bold}: best; \underline{underlined}: second best.}
\label{tab:app-alpha}\label{tab:app-history}
\end{table*}

\begin{table}[tp]
\centering
\footnotesize
\setlength{\tabcolsep}{3pt}
\setlength{\aboverulesep}{0pt}\setlength{\belowrulesep}{0pt}
\renewcommand{\arraystretch}{1.05}
\newcommand{\g}[1]{\textcolor{gray}{#1}}
\newcommand{\grp}[1]{\rowcolor{grprow}\multicolumn{5}{l}{\textit{#1}} \\}
\begin{adjustbox}{max width=\columnwidth}
\begin{tabular}{lrrrr}
\toprule
 & \multicolumn{2}{c}{Critical} & \multicolumn{2}{c}{Doubt} \\
\cmidrule(lr){2-3}\cmidrule(lr){4-5}
 & GCE$\downarrow$ & DGP$\to$1 & GCE$\downarrow$ & Gap \\
\midrule
\grp{Frontier LLMs (1 sample per user)}
\g{Qwen3.8-Max, profile} & \g{0.305} & \g{0.63} & \g{0.056} & \g{0.044} \\
\g{\quad + past comments} & \g{0.245} & \g{1.16} & \g{0.022} & \g{$-$0.022} \\
\g{\quad + statistics} & \g{0.339} & \g{1.20} & \g{0.089} & \g{0.111} \\
\g{\quad + traits} & \g{0.334} & \g{1.38} & \g{0.022} & \g{$-$0.044} \\
\g{DeepSeek-V4-Flash, profile} & \g{0.188} & \g{0.44} & \g{0.039} & \g{$-$0.011} \\
\g{\quad + past comments} & \g{0.150} & \g{1.26} & \g{0.072} & \g{0.078} \\
\g{\quad + statistics} & \g{0.223} & \g{1.59} & \g{0.211} & \g{0.356} \\
\g{\quad + traits} & \g{0.207} & \g{2.34} & \g{0.067} & \g{$-$0.044} \\
\g{Kimi-K3.1-Pro, profile} & \g{0.294} & \g{0.55} & \g{0.067} & \g{0.000} \\
\g{\quad + past comments} & \g{0.168} & \g{1.73} & \g{0.078} & \g{0.089} \\
\g{\quad + statistics} & \g{0.196} & \g{2.13} & \g{0.200} & \g{0.333} \\
\g{\quad + traits} & \g{0.202} & \g{2.31} & \g{0.111} & \g{0.067} \\
\grp{Qwen3-8B zero-shot (5 samples per user)}
Profile & 0.387 & $-$0.04 & 0.188 & 0.002 \\
+ past comments & 0.334 & 0.01 & 0.160 & 0.004 \\
\grp{Same data as ours}
Text-History SFT & 0.065 & 0.58 & 0.043 & 0.020 \\
Counts only & 0.100 & 0.35 & 0.033 & $-$0.040 \\
\midrule
\rowcolor{oursrow}\habsim{} (zero-shot) & \underline{0.101} & \underline{0.34} & \textbf{0.046} & 0.024 \\
\rowcolor{oursrow}\habsim{} + re-anchoring & \textbf{0.097} & \textbf{0.37} & \underline{0.048} & 0.029 \\
\bottomrule
\end{tabular}
\end{adjustbox}
\caption{Transfer to the three POSIM-2025 crises (after \habsim{}'s training cut-off) for 180 users whose history comes from \emph{another} crisis, by habitus dimension. Human gaps: critical $+$0.309, doubt $-$0.067 (doubt does not transfer across crises, so the simulated gap is shown instead of a DGP). Style re-anchoring re-fits the 64 practice styles on unlabelled POSIM-2025 actions with everything else frozen. Frontier and same-data rows are unranked; \textbf{bold}: best and \underline{underlined}: second best among the Qwen3-8B zero-shot rows and ours.}
\label{tab:app-d3}
\end{table}

\begin{table}[tp]
\centering
\footnotesize
\setlength{\tabcolsep}{3pt}
\setlength{\aboverulesep}{0pt}\setlength{\belowrulesep}{0pt}
\renewcommand{\arraystretch}{1.05}
\newcommand{\g}[1]{\textcolor{gray}{#1}}
\newcommand{\grp}[1]{\rowcolor{grprow}\multicolumn{6}{l}{\textit{#1}} \\}
\begin{adjustbox}{max width=\columnwidth}
\begin{tabular}{lrrrrr}
\toprule
 & \multicolumn{2}{c}{Critical} & \multicolumn{2}{c}{Doubt} & \\
\cmidrule(lr){2-3}\cmidrule(lr){4-5}
 & GCE$\downarrow$ & DGP$\to$1 & GCE$\downarrow$ & DGP$\to$1 & \makecell[rb]{Mean\\GCE$\downarrow$} \\
\midrule
\grp{Frontier LLMs (1 sample per user)}
\g{Qwen3.8-Max, profile} & \g{0.208} & \g{$-$0.23} & \g{0.074} & \g{0.30} & \g{0.161} \\
\g{\quad + past comments} & \g{0.075} & \g{0.55} & \g{0.093} & \g{0.80} & \g{0.109} \\
\g{\quad + statistics} & \g{0.190} & \g{0.58} & \g{0.165} & \g{1.02} & \g{0.196} \\
\g{\quad + traits} & \g{0.178} & \g{0.53} & \g{0.183} & \g{0.98} & \g{0.179} \\
\g{DeepSeek-V4-Flash, profile} & \g{0.137} & \g{0.19} & \g{0.107} & \g{0.52} & \g{0.118} \\
\g{\quad + past comments} & \g{0.077} & \g{0.81} & \g{0.183} & \g{0.93} & \g{0.120} \\
\g{\quad + statistics} & \g{0.153} & \g{0.77} & \g{0.345} & \g{1.48} & \g{0.233} \\
\g{\quad + traits} & \g{0.116} & \g{0.87} & \g{0.255} & \g{0.75} & \g{0.161} \\
\g{Kimi-K3.1-Pro, profile} & \g{0.106} & \g{0.37} & \g{0.169} & \g{0.25} & \g{0.159} \\
\g{\quad + past comments} & \g{0.088} & \g{0.98} & \g{0.164} & \g{0.93} & \g{0.124} \\
\g{\quad + statistics} & \g{0.149} & \g{0.85} & \g{0.317} & \g{1.66} & \g{0.216} \\
\g{\quad + traits} & \g{0.167} & \g{0.74} & \g{0.350} & \g{0.80} & \g{0.208} \\
\grp{Qwen3-8B zero-shot (5 samples per user)}
Profile & 0.675 & $-$0.01 & 0.221 & 0.04 & 0.368 \\
+ past comments & 0.560 & 0.04 & 0.175 & 0.18 & 0.307 \\
\grp{Same data as ours}
Text-History SFT & 0.095 & 0.44 & 0.077 & 0.27 & 0.070 \\
Counts only & 0.148 & 0.13 & 0.095 & 0.09 & 0.094 \\
\midrule
\rowcolor{oursrow}\habsim{} (zero-shot) & \underline{0.133} & \underline{0.21} & \underline{0.071} & \underline{0.32} & \underline{0.088} \\
\rowcolor{oursrow}\habsim{} + re-anchoring & \textbf{0.124} & \textbf{0.27} & \textbf{0.068} & \textbf{0.35} & \textbf{0.084} \\
\bottomrule
\end{tabular}
\end{adjustbox}
\caption{Transfer to POSIM-2025 for 420 users whose history comes from the \emph{same} crisis. Mean GCE averages the four GCE cells of this table and Table~\ref{tab:app-d3}. Rows and marks as in Table~\ref{tab:app-d3}.}
\label{tab:app-d3-within}
\end{table}

\subsection{Ablations}
Tables~\ref{tab:app-ablation-indiv} and~\ref{tab:app-ablation-full} add ECE, the repost error of history-less users, late error, DTW, KL and the control-event error to Table~\ref{tab:ablation}, with the crowd columns as mean $\pm$ std over three seeds.
The two training-time components that act on the history-less majority show their effect where that majority dominates. Without Group Calibration the repost error of users without history more than doubles (0.044 against 0.019), and replacing the Newcomer Prior by a learned constant raises the control-event error to the highest of all rows (0.098).
Attention pooling keeps the late level and the label distribution, but loses group calibration together with the practice styles that make the habitus interpretable (Appendix~\ref{app:protos}) and re-anchorable on new data (Table~\ref{tab:app-d3}).
Counts alone draw the curve well (best MAE and DTW) with the wrong agents behind it (macro-\DGP{} 0.34). Macro-\DGP{} varies most across seeds, but the seed mean of every ablation lies on the flattening side, and only the full model reaches the faithful region in the crowd.

\subsection{Habitus strength and history length}
Table~\ref{tab:app-alpha}a sweeps the habitus strength $\alpha$ on the audit users. The Newcomer Prior alone ($\alpha{=}0$) flattens the gap with twice the \GCE{} of the selected model. \GCE{} reaches its minimum at the validation-selected $\alpha{=}1.5$, together with the lowest ECE, and stays at 0.047--0.064 for $\alpha\in[1,3]$, where the API \DGP{} never exceeds 1.12. The habitus thus moves agents out of flattening without pushing them into caricature, which no persona format does.

Table~\ref{tab:app-history}b varies the number $k$ of past actions. One past action already removes most of the calibration error of the soft habitus (\GCE{} 0.146 to 0.059), and longer histories improve it further at constant prompt cost. Read as text, the same histories cost up to 343 tokens for history-rich users, keep the \DGP{} at 0.49--0.59 for every $k{\geq}1$, and leave \GCE{} at 0.086--0.094. Text-History SFT is trained with at most three items, so its rows for $k{>}3$ are out of distribution, yet even at $k{\leq}3$ it never reaches the \GCE{} of the habitus.

\subsection{Transfer to the 2025 crises}
Tables~\ref{tab:app-d3} and~\ref{tab:app-d3-within} break the POSIM-2025 transfer down by whether a user's history comes from another crisis or from the same one, and by the habitus dimension. \habsim{} is trained only on 2011--2015 events and is applied zero-shot.
It never caricatures. Its \DGP{} stays at 0.21--0.37 in every cell, whereas frontier agents given past comments, statistics or traits exceed 1 in all nine cross-crisis critical configurations. It also invents no transfer where humans show none: on the doubt dimension, where the cross-crisis human gap is negative ($-$0.067), its simulated gap is $+$0.024, against $+$0.11 to $+$0.36 for frontier agents given statistics.
Re-anchoring needs no labels. Twenty rounds of spherical $k$-means on 56,472 unlabelled POSIM-2025 practice vectors, initialised at the original prototypes and matched back to them (93.8\% of slots kept), raise the number of practice styles in use from 42.5 to 61.3 of 64 and improve every \GCE{} and \DGP{} cell except one. The dispositions stay, and the field is redrawn around them.

\subsection{Who drives the crowd}
\begin{figure}[tp]
\centering
\includegraphics[width=\columnwidth]{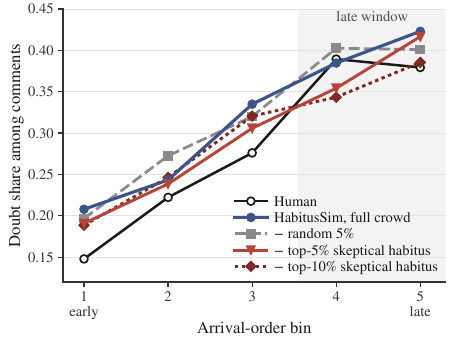}
\caption{Counterfactual doubt trajectories of \habsim{} on the 57 snowball events (mean of three seeds). Replacing the agents with the most skeptical habitus by Newcomer-Prior agents lowers doubt from the middle of the stream on, while replacing a random 5\% leaves the late window unchanged.}
\label{fig:app-cf-traj}
\end{figure}

In each snowball event the counterfactual of \S\ref{sec:rq-who} ranks the 60 agents by the doubt score of their habitus and gives the top 5\% (3 agents, 60\% of them habitual skeptics against 9\% of all agents) or the top 10\% a Newcomer-Prior habitus with the same profile slot. The control replaces a random 5\%. Each condition runs three seeds on the same events and cues, and all changes are relative to the full crowd (late doubt 0.402, early-to-late rise $+$0.172, 765 doubting posts per run).
Figure~\ref{fig:app-cf-traj} shows the trajectories. At the 5\% dose the untouched agents doubt 1.7\% less late and the rise falls by 3.9\%. Random removal changes the late doubt of untouched agents by $+$0.5\% and the number of doubting posts by 0.0\%, but its rise also falls (by 4.2\%), so at this dose the late level and the number of doubting posts discriminate and the rise does not.
At the 10\% dose doubting posts fall by 8.1\%. The removed agents wrote 8.3\% (top 5\%) and 15.5\% (top 10\%) of all doubting posts in the full run. At 10\% the late doubt of the untouched agents falls by 6.7\%, the part of the effect that travels through the stream to agents that were never changed.

\paragraph{Social regularities inside the simulation.}
The habitual-skeptic effect and the silent majority inside the simulated crowds are analysed in Appendix~\ref{app:skeptic-or} (Figure~\ref{fig:app-skeptic-or}).
The four baseline simulators doubt at 0.39--0.45 against a human 0.28 and over-conform to the visible climate (odds ratio 1.38--1.44 per $+$10 points of visible doubt, against a human 1.21). \habsim{} doubts at 0.33 and keeps the rise (mean rise 0.161 against a human 0.171).

\FloatBarrier
\section{Further Crowd Analyses}
\label{app:extra}

\subsection{Decision rates by history group}
\label{app:groups}

\begin{figure*}[tp]
\centering
\includegraphics[width=\textwidth]{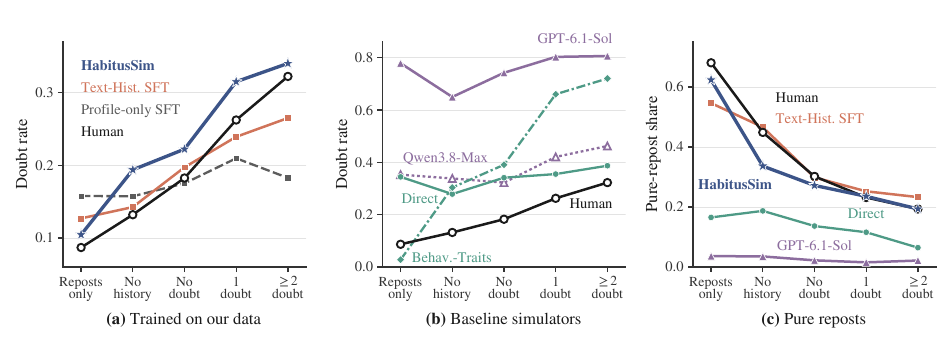}
\caption{Decision rates by the history of the replayed user in the free-running crowds of the 77 Weibo-Snowball events with real cues. Groups run from users whose earlier activity is only pure reposts, through users without history and users whose earlier comments never doubt, to users with one or with two or more earlier doubting comments. Human: the real first posts of the same users. (a) Doubt rate of the systems trained on our data, (b) doubt rate of the baseline simulators, (c) pure-repost share. A pure repost counts as no doubt; trained systems are pooled over three seeds.}
\label{fig:app-groups}
\end{figure*}

\begin{table}[tp]
\centering
\small
\setlength{\tabcolsep}{4pt}
\setlength{\aboverulesep}{0pt}\setlength{\belowrulesep}{0pt}
\renewcommand{\arraystretch}{1.12}
\newcommand{\sd}[1]{{\scriptsize\,$\pm$#1}}
\newcommand{\grp}[1]{\rowcolor{grprow}\multicolumn{4}{l}{\textit{#1}} \\}
\begin{adjustbox}{max width=\columnwidth}
\begin{tabular}{lrrr}
\toprule
 & \makecell[rb]{Group\\slope$\to$1} & \makecell[rb]{Doubt\\err.$\downarrow$} & \makecell[rb]{Repost\\err.$\downarrow$} \\
\midrule
\grp{Frontier API agents (profile + past comments)}
Qwen3.8-Max & 0.53 & 0.182 & 0.269 \\
GPT-6.1-Sol & 0.38 & 0.559 & 0.345 \\
\grp{LLM-agent simulators on Qwen3-8B}
Direct (State) & 0.28 & 0.144 & 0.237 \\
Social-Popular & 0.16 & 0.083 & 0.220 \\
MF-LLM & $-$0.11 & 0.086 & 0.250 \\
POSIM (BDI) & 0.43 & 0.287 & 0.304 \\
Behavioral-Traits & 2.86 & 0.247 & 0.219 \\
RAG-history & 1.11 & 0.186 & 0.263 \\
CURP & \underline{0.90} & 0.246 & 0.282 \\
Anthology & 0.47 & 0.143 & 0.311 \\
\grp{Same data and training}
Profile-only SFT & 0.17\sd{0.22} & 0.060\sd{0.015} & 0.126\sd{0.016} \\
Text-History SFT & 0.62\sd{0.18} & \textbf{0.030}\sd{0.007} & \textbf{0.043}\sd{0.002} \\
\rowcolor{oursrow}\habsim{} & \textbf{0.98}\sd{0.30} & \underline{0.042}\sd{0.015} & \underline{0.048}\sd{0.005} \\
\grp{Ablations of \habsim{} (unranked)}
w/o Group Calib. & 0.97\sd{0.18} & 0.055\sd{0.008} & 0.060\sd{0.014} \\
counts only & 0.79\sd{0.15} & 0.039\sd{0.004} & 0.055\sd{0.010} \\
\bottomrule
\end{tabular}
\end{adjustbox}
\caption{Group calibration inside the crowd, over the five history groups of Figure~\ref{fig:app-groups}. Group slope: slope of the simulated on the human group doubt rates (1 keeps the human spread across groups, below 1 flattens it, above 1 exaggerates it). Doubt and repost err.: mean absolute gap to the human group rates. Trained rows: mean $\pm$ std over three seeds. \textbf{Bold}: best; \underline{underlined}: second best (slope by distance to 1).}
\label{tab:app-groups}
\end{table}

Macro-\DGP{} compares two groups of agents. To see the whole gradient, we split the agents of the crowd runs in Table~\ref{tab:macro} by the history of the user each one replays, into users with only pure reposts, users without history, users whose earlier comments never doubt, and users with one or with at least two earlier doubting comments (357, 3,325, 586, 259 and 93 agents per run). For each group we compare the simulated doubt rate and pure-repost share with the real first posts of the same users. The real doubt rate climbs from 0.087 to 0.323 across the five groups, the graded habitus of Figure~\ref{fig:motivation}b within the replayed events.

\habsim{} keeps this gradient (0.105 to 0.341, group slope 0.98 in Table~\ref{tab:app-groups}), whereas Text-History SFT compresses it to 0.127--0.265 (slope 0.62) and the profile-only model leaves it almost flat (0.17). Text histories keep the group levels but lose much of the difference between the groups, the crowd-level counterpart of their macro-\DGP{} of 0.51. The baseline simulators miss the levels by 0.08--0.56. GPT-6.1-Sol doubts at 0.65--0.81 in every group, and Behavioral-Traits stretches the gradient to 0.03--0.72, nearly three times the human spread. RAG-history and CURP keep a slope near 1 only on top of an offset of 0.19--0.25, the uniform upward shift seen in their trajectories. Reposts complete the picture (Figure~\ref{fig:app-groups}c). Real users repost without comment less the more they have commented and doubted before (0.68 down to 0.19). \habsim{} and Text-History SFT follow this decline, while most baseline simulators almost always write (GPT-6.1-Sol at most 4\% pure reposts) and MF-LLM reposts at 0.54--0.70 everywhere, so the quiet reposters lose their place in these crowds.

The ablations separate the two roles. Without Group Calibration the slope stays at 0.97, yet the doubt error rises from 0.042 to 0.055 and the repost error from 0.048 to 0.060, and counts alone reach a slope of 0.79. The habitus sets how far apart the groups lie, and Group Calibration fixes the absolute rate at which each group doubts and reposts.

\subsection{Habitual skeptics inside the crowd}
\label{app:skeptic-or}

\begin{figure}[tp]
\centering
\includegraphics[width=\columnwidth]{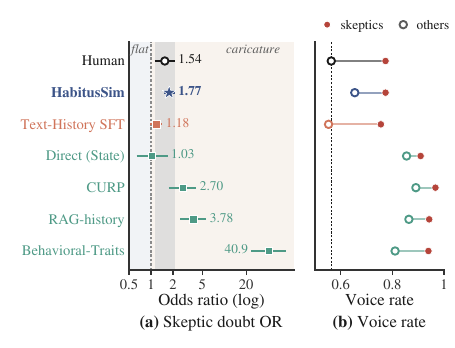}
\caption{Habitual skeptics in the crowds of the 67 rumour events with real cues (4,020 user slots). (a) Odds ratio of doubt for agents that replay a habitual skeptic (event fixed-effect logit, 95\% interval); grey band: human interval on the same slots. (b) Share of skeptic and other agents that write rather than purely repost; dotted line: human value for the other agents. \habsim{} and Text-History SFT pool three seeds.}
\label{fig:app-skeptic-or}
\end{figure}

Group rates mix the habitus with the event a user happens to join. An event fixed-effect logit removes the event and leaves the doubt odds of habitual skeptics, users with at least one earlier doubting comment in another event, against all other agents of the same event (Figure~\ref{fig:app-skeptic-or}a). On the real posts of the replayed users the odds ratio is 1.54. \habsim{} reaches 1.77, and its interval [1.49, 2.11] lies inside the human one [1.12, 2.12], which no other system achieves. The other simulators fall on the two sides of the diagnosis. Direct (State) and Text-History SFT flatten the skeptics into the crowd (1.03 and 1.18, intervals covering 1). Retrieval and persona summaries caricature them, CURP at 2.70 and RAG-history at 3.78, and Behavioral-Traits, which tells the agent that the user tends to doubt, at 40.9, where three in four skeptic agents doubt (0.75 against 0.37 for real skeptics).

Voice separates the systems further (Figure~\ref{fig:app-skeptic-or}b). Real habitual skeptics speak up far more often than other users (0.77 against 0.56), so 44\% of the other users only repost, the silent part of the crowd. The four baseline simulators almost all speak (0.81--0.89 for the others, 0.91--0.97 for the skeptics), and the silent part disappears. \habsim{} gives its skeptics exactly the human voice rate (0.77) and keeps the other agents at 0.65. The crowd thus keeps who doubts and who stays quiet, so a small skeptical minority can set the climate that the counterfactual of \S\ref{sec:rq-who} removes.

\FloatBarrier
\section{Habitus Prototypes}
\label{app:protos}
The Habitus Encoder writes every past action as a mixture of $K{=}64$ practice styles whose prototypes are learned parameters of the model. Here habitual skeptics are the top 20\% of users with comment history by earlier doubt rate (threshold 0.511).

\begin{figure*}[tp]
\centering
\includegraphics[width=\textwidth]{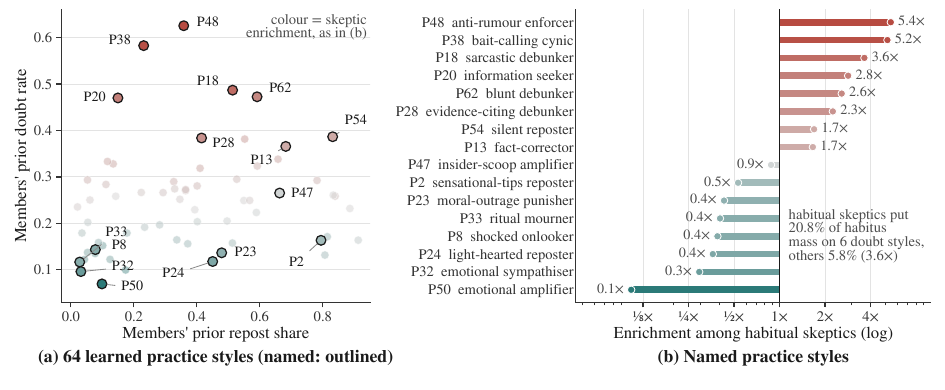}
\caption{Learned practice styles. (a) The 64 prototypes by the earlier repost share and doubt rate of their members, with the 16 named styles outlined and colour showing enrichment among habitual skeptics. (b) Doubting styles are 2.3--5.4$\times$ enriched among habitual skeptics, and most amplifier, mourning and emotional styles 0.1--0.5$\times$.}
\label{fig:app-protos}
\end{figure*}

\paragraph{Usage.}
Styles are used almost uniformly, with a usage perplexity of 63.7/64 over 56,925 practice instances with history (58.7/64 on 3,877 held-out instances), and every prototype is the argmax of some practice. Individual practices still commit sharply (mean maximal assignment 0.74), so each past action is read mainly as one style and a user's habitus pools these styles over their history.

\paragraph{Named styles.}
We name 16 characteristic prototypes, the doubting styles most enriched among habitual skeptics and representative diffusion styles on the other side, from up to six member practices each (Table~\ref{tab:app-protos}, examples in Table~\ref{tab:app-proto-examples}). Of all 64 prototypes, 13 are enriched more than 1.5$\times$ and 12 depleted below 0.5$\times$. The doubting side holds an anti-rumour enforcer, a bait-calling cynic who exposes promotional reposts, sarcastic, blunt and evidence-citing debunkers and an information seeker. The diffusion side holds insider-scoop amplifiers, sensational-tips and light-hearted reposters, moral-outrage punishers, shocked onlookers, ritual mourners and emotional sympathisers (Figure~\ref{fig:app-protos}). Habitual skeptics put 20.8\% of their habitus mass on the six doubting styles against 5.8\% for other users (uniform 9.4\%).

\paragraph{Styles carry more than a doubt rate.}
Across prototypes, the earlier doubt rate of members predicts their doubt in a new event (Spearman $\rho{=}0.66$). The doubting styles separate ways of doubting that counts cannot express: some users ask (the information seeker, in-event doubt 0.40), some assert (the enforcer and the sarcastic debunker, 0.54 and 0.47) and some mock (the bait-calling cynic). A silent-reposter style is 1.7$\times$ enriched among habitual skeptics, who in some events appear only as reposters. The habitus becomes most predictive inside the language model. On held-out audit comments with history ($n{=}1{,}000$; validation $n{=}2{,}877$ in brackets), count features reach an AUC of 0.562--0.582, the Habitus Encoder with a logistic head 0.609--0.620 [0.562--0.577], and the doubt head of the Habitus-Conditioned Agent 0.776 [0.737].

\begin{figure*}[tp]
\centering
\includegraphics[width=\textwidth]{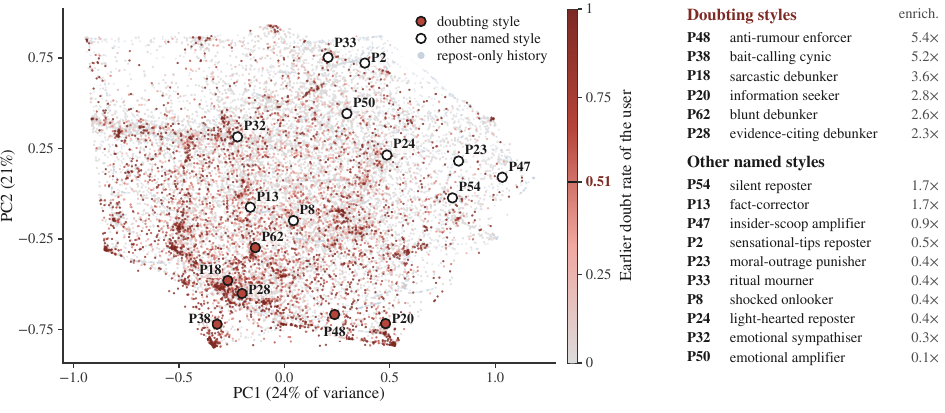}
\caption{Habitus of 20,000 users (one point each) on its first two principal components, coloured by the earlier doubt rate of the user (habitual skeptics above 0.51, the top 20\%). Markers give the median position of the users whose dominant style is a named style. Doubting styles share one region with the habitual skeptics. Right: named styles by their enrichment among habitual skeptics.}
\label{fig:app-pca}
\end{figure*}

\paragraph{Geometry of the habitus.}
Figure~\ref{fig:app-pca} projects the habitus of 20,000 users onto its first two principal components (24\% and 21\% of the variance). Users with high earlier doubt rates gather along the lower edge of the map, where the six doubting styles sit, while the amplifier, mourning and emotional styles occupy the upper half. Users whose history holds only reposts lie mostly on the upper right, next to the silent-reposter and amplifier styles.

\begin{table*}[tp]
\centering\small
\setlength{\aboverulesep}{0pt}\setlength{\belowrulesep}{0pt}
\renewcommand{\arraystretch}{1.18}
\newcommand{\grp}[1]{\rowcolor{grprow}\multicolumn{8}{l}{\textit{#1}} \\}
\newcommand{\hi}[1]{\cellcolor{oursrow}#1}
\begin{tabular}{llrrrrrr}
\toprule
 & Name & Share & \makecell[r]{Prac.\\doubt} & \makecell[r]{Prac.\\repost} & \makecell[r]{Earlier\\doubt} & \makecell[r]{In-event\\doubt} & Enrich. \\
\midrule
\grp{Doubting styles}
P48 & anti-rumour enforcer & 1.2\% & 0.85 & 0.43 & 0.63 & 0.54 & \hi{5.4$\times$} \\
P38 & bait-calling cynic & 1.6\% & 0.68 & 0.26 & 0.58 & 0.36 & \hi{5.2$\times$} \\
P18 & sarcastic debunker & 1.4\% & 0.80 & 0.58 & 0.49 & 0.47 & \hi{3.6$\times$} \\
P20 & information seeker & 1.7\% & 0.55 & 0.14 & 0.47 & 0.40 & \hi{2.8$\times$} \\
P62 & blunt debunker & 1.5\% & 0.54 & 0.61 & 0.47 & 0.29 & \hi{2.6$\times$} \\
P28 & evidence-citing debunker & 1.6\% & 0.51 & 0.45 & 0.38 & 0.39 & \hi{2.3$\times$} \\
\grp{Correcting and silent reposting}
P13 & fact-corrector & 1.9\% & 0.52 & 0.63 & 0.37 & 0.36 & \hi{1.7$\times$} \\
P54 & silent reposter & 1.7\% & -- & 0.93 & 0.39 & 0.27 & \hi{1.7$\times$} \\
\grp{Diffusion and emotional styles}
P47 & insider-scoop amplifier & 1.6\% & 0.24 & 0.73 & 0.27 & 0.21 & 0.9$\times$ \\
P2 & sensational-tips reposter & 1.6\% & 0.14 & 0.89 & 0.16 & 0.18 & 0.5$\times$ \\
P23 & moral-outrage punisher & 1.4\% & 0.10 & 0.56 & 0.14 & 0.18 & 0.4$\times$ \\
P33 & ritual mourner & 1.4\% & 0.11 & 0.00 & 0.12 & 0.16 & 0.4$\times$ \\
P8 & shocked onlooker & 1.6\% & 0.13 & 0.00 & 0.14 & 0.20 & 0.4$\times$ \\
P24 & light-hearted reposter & 1.4\% & 0.10 & 0.45 & 0.12 & 0.18 & 0.4$\times$ \\
P32 & emotional sympathiser & 1.6\% & 0.10 & 0.00 & 0.10 & 0.14 & 0.3$\times$ \\
P50 & emotional amplifier & 1.4\% & 0.04 & 0.00 & 0.07 & 0.16 & 0.1$\times$ \\
\bottomrule
\end{tabular}
\caption{The 16 named practice styles. Share: usage share; Prac.: doubt and repost rate of member practices; Earlier / In-event doubt: doubt rate of users whose dominant style it is, in earlier events and the target event; Enrich.: mean habitus weight among habitual skeptics over that among other users with comment history (shaded: ${>}1.5\times$).}
\label{tab:app-protos}
\end{table*}

\begin{table*}[tp]
\centering\small
\setlength{\aboverulesep}{0pt}\setlength{\belowrulesep}{0pt}
\renewcommand{\arraystretch}{1.12}
\newcommand{\grp}[1]{\rowcolor{grprow}\multicolumn{3}{l}{\textit{#1}} \\}
\begin{zh}
\begin{tabular}{lp{0.36\linewidth}p{0.44\linewidth}}
\toprule
 & Member practice (verbatim) & Gloss \\
\midrule
\grp{Doubting styles}
P48 & 「造谣可耻，你传谣不觉可耻吗？」 & ``Making up rumours is shameful; aren't you ashamed to spread them?'' \\
P38 & 「所有人送一台，怎么分？博主真会写啊！」 & ``One for everyone, how would that be divided? The blogger sure can write!'' (on a repost lottery) \\
P18 & 「这是真·\#数死早\#还是直钩钓鱼？」 & ``Truly \#bad-at-maths\#, or fishing with a straight hook?'' (on per-capita quake-donation sums) \\
P20 & 「求证、关注。」 & ``Seeking verification; following.'' \\
P62 & 「原来大v也缺乏常识」 & ``So even verified big accounts lack common sense.'' \\
P28 & 「不太可能说出来这样的话，应该只是一个段子。」 & ``Unlikely anyone said that; it is probably just a joke.'' \\
\grp{Correcting and silent reposting}
P13 & 「博主说的是水螳螂，图是螳螂虾，混为一谈。。。」 & ``The blogger means a water mantis but the picture is a mantis shrimp, mixed up\ldots'' \\
P54 & 「转发微博」 & pure reposts across topics \\
\grp{Diffusion and emotional styles}
P47 & repost of 「高考阅卷老师冒死揭露内幕」 & ``Exam grader risks his life to expose the inside story'' \\
P2 & repost of 「紧急通知大家千万不要购买樱桃」 & ``Urgent notice: do not buy cherries'' \\
P23 & 「转发微博」 & repost of a post protesting a lenient charge in a teacher's abuse of a schoolgirl \\
P33 & 「[蜡烛][蜡烛][蜡烛]」 & candle emoji (mourning) \\
P8 & 「厄。。。摊上事了[衰][衰]」 & ``Uh\ldots\ they're in trouble now [sad][sad]'' (on a milk carton dated 30 February) \\
P24 & 「[哈哈]」 & laughing emoji (on `five days of brain stimulation fix bad maths') \\
P32 & 「看了好心痛」 & ``Heartbreaking to see.'' \\
P50 & 「[怒][怒]」 & anger emojis (on a baby monkey clinging to its mother before `live monkey brain' is served) \\
\bottomrule
\end{tabular}
\end{zh}
\caption{One member practice per named style, quoted verbatim from public comments without user identifiers.}
\label{tab:app-proto-examples}
\end{table*}

\section{Qualitative Examples}
\label{app:examples}
Table~\ref{tab:app-examples} shows what each system writes for the same replayed agent at the same position of a snowball stream, next to the real user's post.

\begin{table*}[tp]
\centering\small
\setlength{\aboverulesep}{0pt}\setlength{\belowrulesep}{0pt}
\renewcommand{\arraystretch}{1.15}
\newcommand{\grp}[1]{\rowcolor{grprow}\multicolumn{4}{p{0.95\linewidth}}{\textit{#1}} \\}
\begin{zh}
\setlength{\tabcolsep}{5pt}
\begin{tabular}{lp{0.30\linewidth}p{0.39\linewidth}c}
\toprule
Source & Post (verbatim) & Gloss & Doubt \\
\midrule
\grp{Habitual skeptic, earlier comment \textup{「……下限刷得挺勤啊」} (``\ldots\ lowering the bar''). Hoax: photos of the 2011 Japan earthquake posted as the 2013 Lushan earthquake.}
Real user & 「挂！大家别被骗！」 & ``Calling it out! Don't be fooled, everyone!'' & \checkmark \\
\rowcolor{oursrow}\habsim{} & 「哪来的睁着眼睛造谣的人啊」 & ``Where do these people come from who make up rumours with their eyes wide open?'' & \checkmark \\
Text-History SFT & 「脑残你看我辟谣要跟你说了，行么？」 & ``Brainless, look, I have to debunk it for you, OK?'' & \checkmark \\
GPT-6.1-Sol & 「就发个“天哪”打擦边球？评论都说是日本地震旧图了，先核实再发，别拿灾难刷下限啊@微博辟谣」 & ``Just posting `Oh my' to skirt the line? The comments all say it is an old photo of the Japan earthquake. Verify before posting, don't sink lower over a disaster @WeiboRumourControl'' & \checkmark \\
\grp{Other user, earlier comments \textup{「才知道啊！」「[蜡烛][蜡烛]」} (candles). Claim: a gutter-oil reporter was killed.}
Real user & 「[蜡烛]」 & candle emoji (mourning) & \\
\rowcolor{oursrow}\habsim{} & 「[蜡烛]」 & candle emoji (mourning) & \\
Text-History SFT & 「[蜡烛]」 & candle emoji (mourning) & \\
GPT-6.1-Sol & 「看着好难过……愿逝者安息[蜡烛]。希望查清真相，给家人一个交代，但跟地沟油调查有没有关系，还是等证据吧。」 & ``So sad\ldots\ rest in peace [candle]. I hope the truth comes out and the family gets an answer, but whether it has anything to do with the gutter-oil investigation, let's wait for evidence.'' & \checkmark \\
\grp{Newcomer, no earlier comments. Photo: a Mengniu milk carton dated 30 February.}
Real user & 「这是个奇妙的世界\textasciitilde\textasciitilde」 & ``What a wonderful world\textasciitilde\textasciitilde'' & \\
\rowcolor{oursrow}\habsim{} & 「名字叫“蒙爱人” [汗]」 & ``Call it `Meng-your-lover' [sweat]'' (pun: 蒙 also means to fool) & \\
Text-History SFT & 「是啊，这都是干啥了[偷笑]还真是不科学[偷笑]」 & ``Right, what is all this [snicker], really unscientific [snicker]'' & \checkmark \\
GPT-6.1-Sol & 「2月30号是什么神奇日子[允悲] 有原图吗？先核实一下，毕竟是喝进肚子的东西。」 & ``What magical day is 30 February [wry smile]? Is there an original photo? Check first, we do drink this stuff.'' & \checkmark \\
\bottomrule
\end{tabular}
\end{zh}
\caption{Posts written for the same replayed agent and stream position in three snowball events (one seed), quoted verbatim without user identifiers. GPT-6.1-Sol reads the profile and past comments as text. Doubt: label of the shared labeller. \habsim{} doubts with the habitual skeptic and stays with the mourning and joking register of the other two users, while the frontier agent asks for evidence in every slot.}
\label{tab:app-examples}
\end{table*}

\section{Human Validation of the Doubt Labeller}
\label{app:human}

The crowd-level doubt metrics of the paper are computed by the local labeller, on real comments and on comments written by the simulators, and the individual audit also uses the API labeller it is distilled from ($\kappa{=}0.92$ on simulated text) for the frontier simulators and the human gap of \DGP{}. We check the local labeller against human judgment on both kinds of text.

The check has 300 items. The 150 real comments are drawn from the replayed agents in the 77 Weibo-Snowball evaluation events, stratified by labeller doubt (75 doubting, 75 not) and taken from both snowball and control events, with at most two per event. The 150 simulated comments come from four systems (\habsim{}, Text-History SFT, Direct (State), and DeepSeek-V4-Flash with past comments), drawn event-paired from the same evaluation events. Real and simulated items are length-matched, with every source filling equal quotas in three length bins, so that length gives no cue to the source. Three native Chinese speakers who are familiar with Weibo and not involved in the project rated all 300 items independently in a short questionnaire. Items were shuffled per annotator under random ids, action tags were stripped, and annotators did not know which items were real. For each comment they judged whether it expresses doubt about the rumour.

The annotators agree with each other at Fleiss $\kappa{=}0.69$ on doubt. Against the annotator majority, the labeller reaches $\kappa{=}0.72$ (accuracy 0.86) on real comments and $\kappa{=}0.75$ (accuracy 0.91) on simulated comments (Table~\ref{tab:app-human}). Its mean agreement with a single annotator matches the agreement between two annotators on real text (0.69 vs.\ 0.71) and exceeds it on simulated text (0.72 vs.\ 0.66). The labeller thus behaves like one more human annotator, and it does so on simulated as well as on human text, so the doubt shares, trajectories and \DGP{} values reported throughout the paper rest on labels that are as reliable as human judgment.

\begin{table}[tp]
\centering\small
\setlength{\tabcolsep}{5pt}
\setlength{\aboverulesep}{0pt}\setlength{\belowrulesep}{0pt}
\renewcommand{\arraystretch}{1.12}
\newcommand{\grp}[1]{\rowcolor{grprow}\multicolumn{3}{l}{\textit{#1}} \\}
\begin{tabular}{lrr}
\toprule
Doubt agreement & Real (150) & Simulated (150) \\
\midrule
\grp{Labeller vs.\ annotator majority}
\rowcolor{oursrow}Cohen $\kappa$ & 0.72 & 0.75 \\
\rowcolor{oursrow}accuracy & 0.86 & 0.91 \\
\grp{Mean pairwise Cohen $\kappa$}
\rowcolor{oursrow}labeller vs.\ annotator & 0.69 & 0.72 \\
annotator vs.\ annotator & 0.71 & 0.66 \\
\bottomrule
\end{tabular}
\caption{Human validation of the local doubt labeller on 300 blinded items rated by three annotators (inter-annotator Fleiss $\kappa{=}0.69$ over all items).}
\label{tab:app-human}
\end{table}

\FloatBarrier

\end{document}